\pdfoutput=1
\documentclass{article}

\usepackage{microtype}
\usepackage{graphicx}
\usepackage{subcaption}
\usepackage{booktabs}
\usepackage{hyperref}

\makeatletter\@namedef{ver@algorithmic.sty}{}\makeatother

\usepackage[preprint]{icml2027}
\makeatletter\renewcommand{\Notice@String}{}\makeatother

\usepackage[T1]{fontenc}
\usepackage[utf8]{inputenc}
\usepackage{amsmath}
\usepackage{amssymb}
\usepackage{mathtools}
\usepackage{multirow}
\usepackage{colortbl}  %
\usepackage{arydshln}  %
\usepackage{algpseudocode}
\usepackage{enumitem}
\usepackage{fvextra}  %
\usepackage{adjustbox}  %
\usepackage{placeins}  %

\newif\ifdraft
\drafttrue

\ifdraft
  \newcommand{\tbd}{\textcolor{red!75!black}{xx.x}}
  
  \newcommand{\note}[1]{\textcolor{blue!70!black}{[#1]}}
\else
  \newcommand{\tbd}{??}
  
  \newcommand{\note}[1]{}
\fi

\newcommand{\method}{\textsc{Ripple}}       %

\newcommand{\dtrain}{D_{\mathrm{train}}} %
\newcommand{\env}{\mathcal{E}}  %
\newcommand{\stest}{S_{\mathrm{test}}}   %
\newcommand{\phat}{\hat{p}}
\newcommand{\bank}{\tilde{D}}               %
\newcommand{\band}{D}                     %
\newcommand{\prop}{P}   %
\newcommand{\solver}{\theta}   %
\newcommand{\judge}{J}   %

\definecolor{hmc}{RGB}{49,130,189}

\makeatletter\providecommand{\@LN}[2]{}\providecommand{\@LN@col}[1]{}\makeatother



\usepackage[colorinlistoftodos,textsize=small]{todonotes}

\icmltitlerunning{\textsc{Ripple}: Recursive Parametric Improvement by Proposing, Learning and Judging without Supervision}

\begin{document}
\newcommand{\coderepo}[1]{\href{https://github.com/sitaocheng/Ripple}{#1}}

\newcommand{\uwlogo}[1][10pt]{\raisebox{-0.12\height}{\includegraphics[height=#1]{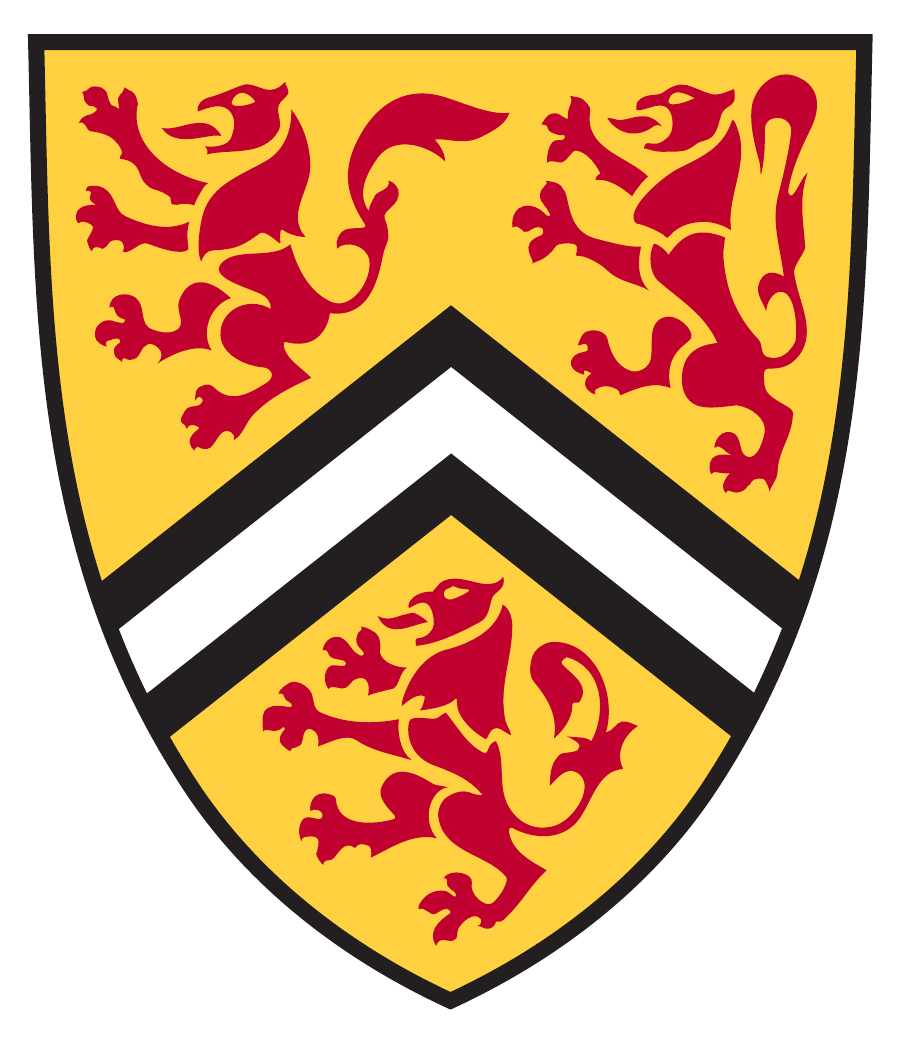}}}
\newcommand{\samlogo}[1][9pt]{\raisebox{-0.08\height}{\includegraphics[height=#1]{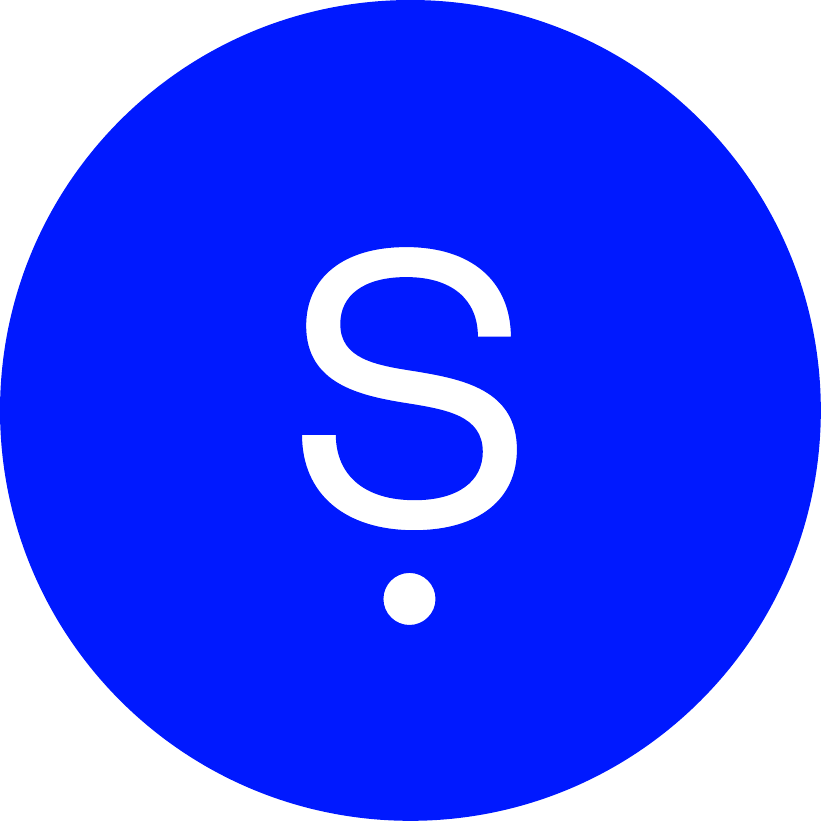}}}
\newcommand{\uwsym}{\raisebox{-4.2pt}[6pt][0pt]{\uwlogo}}
\newcommand{\samsym}{\raisebox{-4.2pt}[6pt][0pt]{\samlogo}}
\twocolumn[
  \icmltitle{\texorpdfstring{\raisebox{-0.12em}{\includegraphics[height=1.0em]{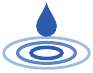}}\,}{}\textsc{Ripple}: Recursive Parametric Improvement by
  \\ Proposing, Learning and Judging 
  without Supervision}

  \icmlsetsymbol{equal}{*}
  \icmlsetsymbol{intern}{*}
  \icmlsetsymbol{uw}{\uwsym}
  \icmlsetsymbol{sam}{\samsym}
  \begin{icmlauthorlist}
    \icmlauthor{Sitao Cheng}{uw,intern}
    \icmlauthor{O. Ozan Koyluoglu}{sam}
    \icmlauthor{Thejas Venkatesh}{sam}
    \icmlauthor{Richard Diehl Martinez}{sam}
    \icmlauthor{Ashwin Paranjape}{sam}
    \icmlauthor{Victor Zhong}{uw}
    \icmlauthor{Yuhao Zhang}{sam}
  \end{icmlauthorlist}
  \icmlcorrespondingauthor{Sitao Cheng}{sitao.cheng@uwaterloo.ca}
  \icmlcorrespondingauthor{Victor Zhong}{vzhng@uwaterloo.ca}
  \icmlcorrespondingauthor{Samaya AI}{research@samaya.ai}

  \icmlkeywords{Self-improvement, Self-play, Language Agents, Reinforcement Learning, LLM Judges}

  \vskip 0.17in
]

\printAffiliationsAndNotice{\raggedright\hspace*{-1.8em}\hspace*{\footnotesep}\textsuperscript{*}Work done during an internship at Samaya AI.\par\noindent\uwlogo[8pt]\,University of Waterloo\enspace\samlogo[7.2pt]\,Samaya AI}

\begin{abstract}

We study how a language agent improves its own weights in new environments without supervision: no labelled tasks, given verifier, or stronger teacher.
Previous recursive improvement methods have studied verifiable tasks, \textit{e.g.,} math and code, but do not transfer to agentic environments where a long episode ends with a sparse outcome.
We propose \textbf{\method{}}, where one base model acts in three co-evolving roles that train each other in rounds: a proposer writes tasks, a solver learns from them, and a judge rates each episode.
The judge rewards the proposer for tasks at the capability boundary of the solver, and gives the solver a dense reward by ranking the episodes on each task by progress.
We experiment with Qwen3-4B and 8B in four multi-step domains across seven benchmarks.
Despite not using any labelled examples, \method{} raises test success from 26.9\% to 92.5\% in ALFWorld, from 17.0\% to 32.4\% in ScienceWorld and from 2.2\% to 69.5\% in WebShop, approaching GRPO on the full labelled training set with the same number of solver steps.
On four multi-hop SearchQA benchmarks, \method{}'s average exact match exceeds Search-R1 trained on labelled data by 7.3 points, surpassing previous data-free methods by 3.8 to 11.2 points.
We show that across rounds, the capability boundary expands as the agent improves. The proposed tasks become harder autonomously, without any information about test tasks.
Code will be at \coderepo{link}.
\end{abstract}

\begin{figure*}[t]
  \centering
  \begin{minipage}[b]{0.325\textwidth}\centering
    {\small \textbf{(a) Problem formulation}}\\[0pt]
    \includegraphics[height=4.cm]{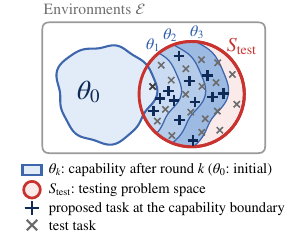}
  \end{minipage}\hfill
  \begin{minipage}[b]{0.365\textwidth}\centering
    {\small \textbf{(b) One round of \method{}}}\\[0pt]
    \includegraphics[height=4.cm]{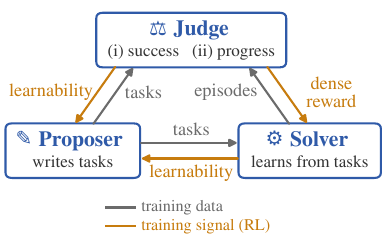}
  \end{minipage}\hfill
  \begin{minipage}[b]{0.31\textwidth}\centering
    {\small \textbf{(c) Main results}}\\[0pt]
    \includegraphics[height=4.cm]{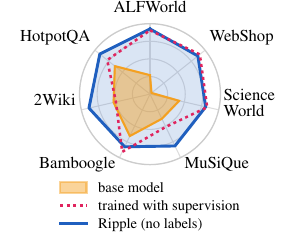}
  \end{minipage}
  \vspace{-19pt}
\caption{\textbf{(a)} Without supervision, an agent $\theta_0$ expands its capability boundary in the environments $\env$ over rounds by learning on self-proposed tasks ($+$). Tasks ($\times$) in testing problem space $\stest$ measure it, \textit{never seen in training}. \textbf{(b)} $\theta_0$ initializes the three roles, and each round trains all three with signals from the others. The judge decides \textit{(i)} whether an episode succeeds, which gives the learnability of a task, and \textit{(ii)} which episode makes more progress, which gives the solver a dense reward. 
  \textbf{(c)} Results of Qwen3-4B on seven benchmarks. Baselines with supervision: GRPO on the full training set with the same number of solver steps, and Search-R1 \citep{jin2025search}.
  }
  \label{fig:overview}
    \vspace{-8pt}
\end{figure*}

\section{Introduction}
\label{sec:intro}

Humans learn from experience, autonomously improving through practice slightly beyond their current ability \citep{vygotsky1978mind,oudeyer2007intrinsic}.
How to autonomously improve machines through capability expansion with limited supervision has been a long-standing question
\citep{oudeyer2007intrinsic,lewis2017deal,silver2025era}.
Current language agents learn in new environments mainly from large-scale training data such as expert demonstrations and labelled tasks with verifiers \citep{zhang2025earlyexperience,feng2025gigpo,zhou2024pae}.
Such training data are expensive to build and overfit the agent to the training problem space.
Recent recursive self-improvement (RSI) systems automate this process with a proprietary teacher that writes the training recipe or the harness of the target agent from validation signals \citep{lu2024aiscientist,novikov2025alphaevolve,karpathy2026autoresearch,agrawal2025gepa}. Instead of assuming access to large-scale training data or powerful frontier teachers, we study the following research question (Figure~\ref{fig:overview}a):
{\setlength{\topsep}{2pt}\setlength{\partopsep}{0pt}\begin{quote}
\textit{How can a multi-step agent find its own training tasks to extend its capability boundary, given only the environment, with no labelled tasks, verifier or stronger teacher?}
\end{quote}}
Systems where a model trains on self-proposed tasks work in math and code, where each task comes with a verifiable answer \citep{zhao2025absolute,huang2025rzero}.
Multi-step environments pose two additional challenges. First, the sparse outcome reward carries little information over a long episode. Second, a task is useful only if it lies at the agent's current capability boundary, neither too easy nor too hard, and the agent must find such tasks on its own.

In this paper, we propose {r}ecurs{i}ve {p}arametric improvement by {p}roposing, {le}arning and judging (\textbf{\method{}}), a co-evolving system that expands the agent's own capability boundary in new environments without supervision (Figure~\ref{fig:overview}b).
In \method{}, one base model initializes three roles: a proposer that writes tasks by interacting with the given environment, a solver that learns from them, and a judge that rates each episode.
Training progresses in rounds.
In each round, the proposer writes tasks in the environment, and the solver attempts each task several times.
The judge then decides \textit{i)} whether an episode succeeds, which keeps the tasks at the capability boundary of the solver and rewards the proposer for learnable tasks, and \textit{ii)} which episode on a task makes more progress, which gives the solver a dense reward.
To train the judge, we take successful episodes of the solver, judged by the previous judge, and remove or replace steps in them to create partial failures. These successes and failures teach the judge both success and progress.
\method{} does not rely on labelled data, or assume access to existing verifiers or teachers.
The test set and the official engines are not used during training.
They are used only for evaluation.

We test \method{} with Qwen3-4B and 8B \citep{yang2025qwen3} in four multi-step domains, across seven benchmarks (Figure~\ref{fig:overview}c): ALFWorld \citep{shridhar2020alfworld}, ScienceWorld \citep{wang2022scienceworld}, WebShop \citep{yao2022webshop}, and four multi-hop SearchQA benchmarks: HotpotQA \citep{yang2018hotpotqa}, 2WikiMultiHopQA \citep{ho2020twowiki}, MuSiQue \citep{trivedi2022musique} and Bamboogle \citep{press2023bamboogle}.
\method{} approaches GRPO \citep{shao2024deepseekmath} on the full labelled training set with the same number of solver steps in ALFWorld, ScienceWorld and WebShop, without using any labelled examples, external verifiers or external teachers.
In SearchQA, \method{} achieves the highest average exact match on multi-hop benchmarks among data-free methods, and exceeds Search-R1, which trains on labelled questions.
Across rounds, \method{}'s capability boundary expands in every domain, as it improves on the testing problem space, while the proposed tasks become harder (\S\ref{sec:boundary}). We summarize our contributions:
\begin{itemize}[leftmargin=*,itemsep=1pt,topsep=2pt]
  \item \method{}, a framework in which a proposer, a solver and a judge co-evolve from a base model in a new environment, with no given verifier, teacher or labelled data (\S\ref{sec:problem},~\ref{sec:method}).
  \item The design of the information flow between the three roles: the success judgments of the judge reward the proposer for learnable tasks, its progress judgments give the solver a dense reward, and the proposed tasks and their episodes train the solver and the judge (\S\ref{sec:method}).
  \item Experiments in four agentic domains across seven benchmarks, and analyses of the gain of each role and of the expansion of the capability boundary across rounds (\S\ref{sec:experiments},~\ref{sec:analysis}).
\end{itemize}

\section{Related Work}
\label{sec:related}

\textbf{Recursive self-improvement.}
RSI systems differ in the target they improve, the source of tasks and reward \citep{chen2026recursive} (Table~\ref{tab:settings}).
In AutoResearch, a strong teacher refines the training recipe of a target model based on validation performance \citep{lu2024aiscientist,novikov2025alphaevolve,karpathy2026autoresearch,rank2026posttrainbench}.
Harness-based methods keep the weights fixed and improve skills and memory \citep{wang2023voyager,wang2024awm,ouyang2025reasoningbank}, contexts \citep{zhang2025ace} or the scaffold code itself \citep{lee2026metaharness,zhang2025darwin,zhang2026selfharness,xia2026rrsi}.
Both lines need a strong teacher and a development set.
Parametric self-improvement, in contrast, needs no supervision: the model writes tasks that challenge itself and learns from outcome signals, mainly in math and code \citep{zhao2025absolute}.
\method{} differs in three ways: \textit{a)} The harness stays fixed. The model improves its own weights. \textit{b)} No supervision: no labelled data, given verifier or stronger teacher. \textit{c)} The model itself reads the observations from the environment to rate the progress of episodes, giving a dense reward.
\begin{table}[t]
\centering
\caption{Self-improvement methods. Target: what improves. Reward source: sparse (checks only the outcome, \textit{e.g.,} a verifier or validation score) or dense (credits progress). $\dtrain$: labelled tasks. $\theta$: the agent. $H$: harness. $y$: given verifier. $\hat{y}$: verifier proposed by $\theta$ or majority vote over its episodes. $\env$: environments.}
\vspace{-5pt}
\label{tab:settings}
\small
\setlength{\tabcolsep}{4pt}
\renewcommand{\arraystretch}{1.1}
\begin{adjustbox}{max width=\linewidth}  %
\begin{tabular}{@{}llll@{}}
\toprule
\textbf{Method} & \textbf{Target} & \textbf{Task source} & \textbf{Reward source} \\
\midrule
AutoResearch & \textit{recipe} & $\dtrain$ & $y$~~~(sparse) \\
Harness RSI & $H$ & $\dtrain$ & $y$~~~(sparse) \\
Agentic RL & $\theta$ & $\dtrain$ & $y$~~(sparse/dense) \\
Parametric self-improve & $\theta$ & $\theta$ & $\hat{y}$ by $\theta$ ~~(sparse) \\
\rowcolor{hmc!14}
\textbf{\method{} (ours)} & $\theta$ & $\theta$, $\env$ & $\theta$, $\env$~~(\textbf{dense}) \\
\bottomrule
\end{tabular}
\vspace{-10pt}
\end{adjustbox}
\end{table}

\textbf{Learning without supervision.}
In verifiable tasks, \textit{e.g.,} math and code, a proposer writes problems and the solver's answers are checked by outcome signals \citep{zhao2025absolute,kuba2025lsp,liu2025spice,li2026rquest,li2026rdiverse}.
Some methods add a few labelled examples to guide the proposer \citep{yu2025rfew,fang2025serl,chen2025multiagent}.
Search agents extend the idea to question answering: the proposer writes questions whose answers can be checked against retrieved documents \citep{lu2025ssp,yue2026drzero,qian2026drfree,zhang2026piplay,tan2026searchmaster,fu2026sesa}.
These methods need an easy-to-verify answer. Their reward typically carries little information over a long episode in multi-step environments. \method{} ranks its episodes with progress information, which co-evolves with the system and gives a denser learning signal.

\textbf{Agent evolution in multi-step environments.}
Standard RL trains an agent on a fixed training set, with one reward per episode \citep{shao2024deepseekmath}. Recent work extracts more from this fixed set via step-level credit \citep{feng2025gigpo}, expert demonstrations \citep{zhang2025earlyexperience,zhang2026qevolve}, skill composition \citep{cheng2025derl,cheng2026x} or self-distillation \citep{zhao2026opsd,hubotter2026sdpo,lu2026sdar}, or extends it with new tasks derived from failed episodes \citep{qi2024webrl}.
Self-evolving agents go further and write new tasks by exploration \citep{zhong2020grounded,murty2024bagel,zhai2025agentevolver}. They judge outcomes with a fixed evaluator \citep{zhou2024pae,pan2024autonomous,sun2025seagent} or a verifier written together with each task \citep{zhou2025selfchallenging,xia2025agent0,wei2025selfplay,liu2026spade,wang2026agentworld,liu2026explorerzero}, where the signal does not change as the agent improves.
In \method{}, we propose tasks at the solver's capability boundary in each round, while a judge providing dense reward co-evolves with the proposer and solver.

\section{Problem Definition: Recursive Parametric Improvement}
\label{sec:problem}

\begin{figure*}[t]
  \centering
  \includegraphics[width=\textwidth]{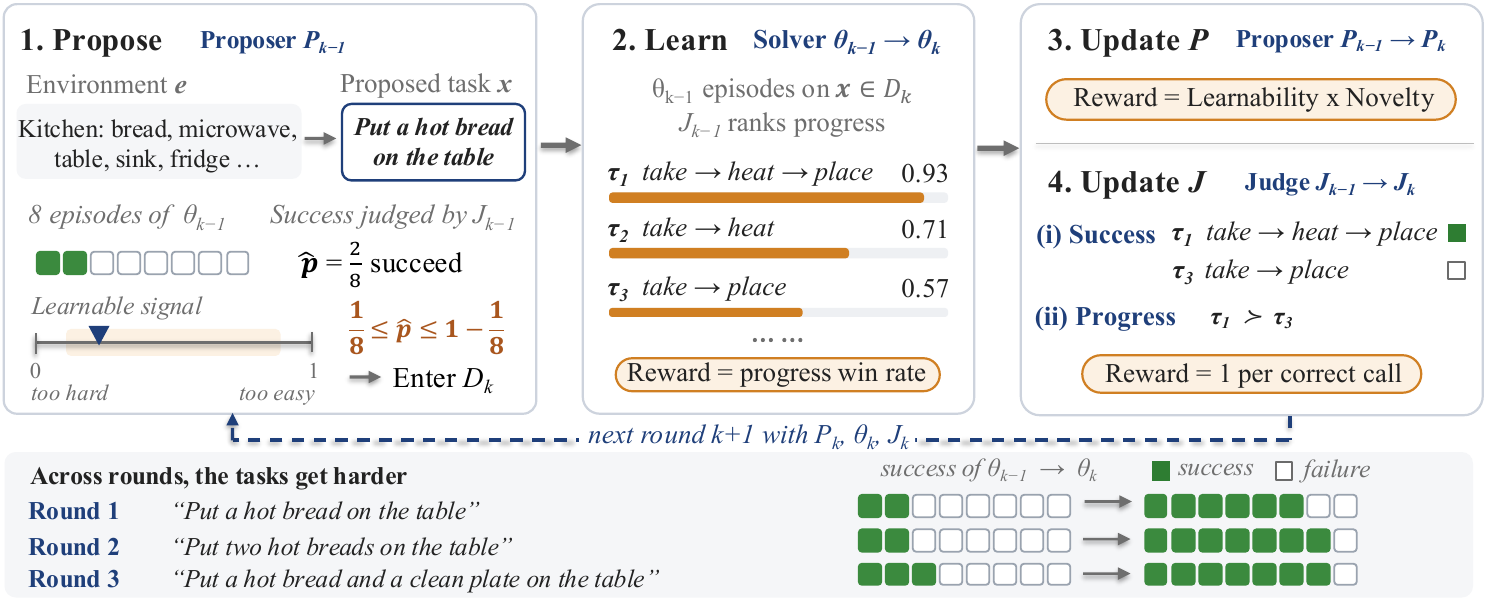}
\vspace{-16pt}
\caption{Running example of \method{} in ALFWorld, with the three roles and their co-evolving signals (\S\ref{sec:method}). The proposer writes tasks for environments $e \in \env$. The solver attempts each task several times, and the judge decides which tasks are learnable. The solver then learns from these tasks with a dense reward from the judge. The judge is trained on the proposed tasks to judge both success and progress, with positive and negative examples bootstrapped from the previous judge. $\hat p$: share of episodes that the judge accepts.}
\vspace{-8pt}
  \label{fig:example}
\end{figure*}

\textbf{Setting (Figure~\ref{fig:overview}a).}
We are given a family $\env$ of environments with shared actions, dynamics and observations but no pre-defined tasks.
Each environment $e \in \env$ is a concrete world, such as a household with rooms and objects in ALFWorld, a lab scene in ScienceWorld, a product page in WebShop, or a document in SearchQA.
An agent parameterized by $\theta$ acts in an environment $e$ through a fixed harness $H$, starting from a text description of $e$.
A task $(x, y)$ in $e$ has a description $x$ and a verifier $y$.
An episode $\tau = (a_1, o_1, \dots, a_T, o_T)$ is the sequence of actions and observations of the agent $\theta$ on $x$ in $e$, and $\mathrm{succ}_y(\tau) \in \{0, 1\}$ says whether $\tau$ completes $x$ according to $y$.
A sparse verifier returns only $\mathrm{succ}_y(\tau)$, while a dense verifier also credits partial progress, \textit{e.g.,} the share of subgoals reached.

\textbf{Capability boundary.}
The \emph{problem space} $S$ of $\env$ holds every task in every environment $e \in \env$.
The \emph{capability region} $C(\theta) \subseteq S$ holds the tasks that the agent $\theta$ can complete. We call the border of $C(\theta)$ the \emph{capability boundary} of $\theta$.

\textbf{Goal.}
Given an initial agent $\theta_0$ and the environments $\env$, which define the problem space $S$ but provide no tasks, the agent expands its capability boundary in $S$ on its own, without labelled data, a given verifier or a teacher.
A benchmark samples test tasks from a \emph{testing problem space} $\stest \subseteq S$ (red circle in Figure~\ref{fig:overview}a). 
We evaluate the final agent on $\stest$ as \textit{a proxy} for how far its capability boundary has expanded.

\textbf{The training signal.}
The agent $\theta$ trains with a reward $r(x, \tau)$ for each episode $\tau$ on a task $x$.
With a given verifier, the reward is $\mathrm{succ}_y(\tau)$.
Without one, the reward should estimate the probability of success:
\begin{equation}
  r(x, \tau) = p\big(\mathrm{succ}_y(\tau) = 1 \mid x, \tau\big).
  \label{eq:posterior}
\end{equation}
Previous work estimates Eq.~\ref{eq:posterior} with a proposer-written verifier $\hat y$ \citep{zhao2025absolute}, a majority vote over the episodes on $x$ \citep{huang2025rzero}, or a teacher model that is often stronger than $\theta$.
These estimates give a sparse outcome signal: every failed episode gets the same reward, although some failures get further than others.
We instead obtain the reward from a separate judge model that reads the observations $o_1, \dots, o_T$ from $e$ and co-evolves with the proposer and solver through training (\S\ref{sec:method}).
The judge compares episodes on the same task, and the reward of an episode is its win rate in progress against the others (Eq.~\ref{eq:reward}), in the spirit of tournament ranking \citep{zhang2026arenarl}.
This dense reward tells the solver which attempt gets further to the goal, also among failed episodes. In our ablations, this judge reward outperforms the outcome rewards of a proposer-written verifier and of a majority vote (\S\ref{sec:ablation}).

\textbf{Capability expansion.}
The agent expands its capability region $C(\theta)$ recursively in rounds $k = 1, \dots, K$.
Round $k$ starts from the agent $\theta_{k-1}$.
A task source provides the task set $D_k$ of round $k$: a set of task descriptions $x$, each posed in an environment $e \in \env$. Without a given verifier, $D_k$ holds no $y$.
The agent $\theta_{k-1}$ then trains on $D_k$ for a fixed number of steps with the reward $r_k(x, \tau)$ of round $k$, an estimate of Eq.~\ref{eq:posterior}, which gives $\theta_k$:
\begin{equation}
  \theta_k = \arg\max_{\theta}\; \mathbb{E}_{x \sim D_k,\, \tau \sim \theta(\cdot \mid x, e)}\big[r_k(x, \tau)\big].
  \label{eq:round}
\end{equation}
Each round is a standard RL problem. It expands the capability boundary when $C(\theta_k)$ gains tasks outside $C(\theta_{k-1})$. As the boundary moves, the next round needs new tasks at the new boundary.

\section{\method{}: Co-evolving the Proposer, Solver and Judge without Supervision}
\label{sec:method}

\begin{algorithm}[t]
\caption{\method{}}
\label{alg:elj}
\small
\begin{algorithmic}[1]
\Require model $\theta_0$, environments $\env$, rounds $K$, group size $G$
\State $P_0, J_0 \gets \theta_0$
\For{$k = 1, \dots, K$}
  \State $\bank_k \gets$ tasks $x \sim P_{k-1}(\cdot \mid e)$, $e \in \env$ \Comment{propose}
  \State $\band_k \gets$ Eq.~\ref{eq:band}: $\phat$ by $J_{k-1}$ on $G$ episodes of $\theta_{k-1}$
  \State $\theta_k \gets$ train $\theta_{k-1}$ on $\band_k$, Eq.~\ref{eq:reward} \Comment{learn}
  \State $P_k \gets$ train $P_{k-1}$ on $\bank_k$, Eq.~\ref{eq:proposer} \Comment{proposer update}
  \State $J_k \gets$ train $J_{k-1}$ on bootstrapped episodes \Comment{judge update}
\EndFor
\State \Return $\theta_K$
\end{algorithmic}
\end{algorithm}

In \method{} (Algorithm~\ref{alg:elj}, Figure~\ref{fig:example}),
$\theta_0$ initializes three roles (\S\ref{sec:roles}): a proposer writes tasks, a solver learns from them, and a judge rates each episode. Each round (Eq.~\ref{eq:round}) runs four stages:
\emph{\textbf{1)} Propose}, the proposer writes tasks at the capability boundary of the current solver, measured by the judge. \emph{\textbf{2)} Learn}, the solver trains on them with a dense reward from the judge. \emph{\textbf{3)} Proposer update} rewarded for learnable, novel tasks. \emph{\textbf{4)} Judge update} on the current solver's episodes to keep up with it.
By doing this, \method{} needs only an environment: no dependency on labelled data, given verifiers or a stronger teacher model.

\subsection{Initialization of Three Roles}
\label{sec:roles}
Each episode runs in an environment $e \in \env$ (Figure~\ref{fig:example}, \S\ref{sec:problem}).
\textbf{Proposer $\prop$} reads $e$ and writes task descriptions $x \sim \prop(\cdot \mid e)$, such as \textit{``Put a hot bread on the table''} in \textit{a kitchen with bread, a microwave, a table, ...}, or {a request for a product with properties} from a web page.
Given $x$ and the interaction history, the \textbf{Solver $\solver$} outputs the next action $a_t \sim \solver(\cdot \mid x, e, a_1, o_1, \dots, o_{t-1})$, \textit{e.g.,} \textit{``heat bread 1 with microwave 1''} in ALFWorld, and then $e$ returns $o_t$.
\textbf{Judge $\judge$} takes the place of the verifier. To obtain a task at the boundary, neither too easy nor too hard, the judge needs to tell not only if an episode succeeds but also which episode gets further. It reads a task $x$ and its episodes, and outputs two judgments:
\textit{(i)} \emph{Success} $\judge(\textsc{yes} \mid x, \tau)$ estimates the probability that $\tau$ completes $x$, \textit{i.e.,} $\mathrm{succ}_y(\tau)$ in Eq.~\ref{eq:posterior}. 
We leverage the judge outputs to estimate the success rate of a task (see Eq.~\ref{eq:phat}), which we then use to guide the selection of training tasks and reward the proposer.
\textit{(ii)} \emph{Progress} $\judge(\tau_a \succ \tau_b \mid x)$ compares two episodes $\tau_a$ and $\tau_b$ of the solver on the same task $x$ and estimates the probability that $\tau_a$ makes more progress on $x$ than $\tau_b$. It gives the solver a dense reward (Eq.~\ref{eq:reward}): an episode that takes and heats the bread but does not place it beats one that takes and places the bread without heating it.

\subsection{Co-evolution in a Round}
\label{sec:round}

\textbf{Propose.}
The proposer $P_{k-1}$ writes tasks $x \sim P_{k-1}(\cdot \mid e)$ for environments $e \in \env$, which form the proposed task set $\bank_k$. The solver $\theta_{k-1}$ runs a group of $G$ episodes $\tau_{x,1..G}$ on each task $x \in \bank_k$ in its environment $e$.
The solver learns most from tasks at its capability boundary: an easy task teaches it nothing new, and one that it never completes is too far from what it can do \citep{vygotsky1978mind,bae2025online}.
The judge $J_{k-1}$ therefore judges whether each episode in the group succeeds, and the success rate of a task is the share of its episodes that the judge accepts:
\vspace{-3pt}
\begin{equation}
  \phat_k(x) = \frac{1}{G}\sum_{g=1}^{G} \mathbb{I}\!\left[J_{k-1}(\textsc{yes} \mid x, \tau_{x,g}) > \tfrac{1}{2}\right].
  \label{eq:phat}
\end{equation}\vspace{-3pt}
The training tasks $\band_k \subseteq \bank_k$ are those the solver completes in some but not all episodes, at its capability boundary (\S\ref{sec:problem}):
\begin{equation}
  \band_k = \{x \in \bank_k : 1/G \leq \phat_k(x) \leq 1 - 1/G\}.
  \label{eq:band}
\end{equation}
In Figure~\ref{fig:example}, the judge $J_{k-1}$ accepts $\phat=2/8$ episodes of $\theta_{k-1}$ on \textit{``Put a hot bread on the table''}, so this task enters $\band_k$.
A task that the solver completes in all $8$ episodes, such as \textit{``put a bread on the table''}, is too easy and is left out.

\textbf{Learn.}
The solver trains from $\theta_{k-1}$ on $\band_k$ by GRPO \citep{shao2024deepseekmath} for a fixed number of steps and gives $\theta_k$.
An outcome reward gives every failed episode the same value, although some failures get much further than others.
Comparing the episodes on the same task tells the solver which attempt gets further, so the reward of episode $g$ is its win rate in progress against the other episodes on the task:
\begin{equation}
  r_g = \frac{1}{G-1}\sum_{h \neq g} J_{k-1}(\tau_g \succ \tau_h \mid x),
  \label{eq:reward}
\end{equation}
where each progress judgment is the mean over both orders of presentation. The advantage is $(r_g - \mathrm{mean}(r)) / \mathrm{std}(r)$ over the $G$ episodes.
In Figure~\ref{fig:example}, episode $\tau_1$ takes, heats and places the bread and gets the highest reward. $\tau_2$ only takes and heats it, and $\tau_3$ takes and places it without heating.
An outcome reward gives the failures $\tau_2$ and $\tau_3$ the same value $0$, but the win rate ranks $\tau_2$ above $\tau_3$.

\textbf{Proposer update.}
The proposer should write tasks at the solver's capability boundary, neither too easy nor too hard, that the solver has not seen before. We model these two properties by learnability and novelty. The proposer $P_k$ trains from $P_{k-1}$ by policy gradient on $\bank_k$ with the reward
\begin{equation}
  R(x) = L(x)\cdot \nu(x).
  \label{eq:proposer}
\end{equation}
The learnability $L(x) = \phat_k(x)\big(1-\phat_k(x)\big)$ is $0$ for a task that the solver completes in every episode (too easy) or in none (too hard or invalid), and largest for tasks that the solver completes in half of its episodes \citep{rutherford2024noregrets,foster2025learnability}.
Following novelty search~\citep{lehman2011abandoning} and the diversity terms of prior proposers~\citep{huang2025rzero,li2026rdiverse}, the novelty $\nu(x) = 1 - \max_{x'} \cos\big(\phi(x), \phi(x')\big)$ rewards a task $x$ whose embedding $\phi(x)$ is far from the tasks $x'$ of earlier rounds. It moves the proposer away from tasks that the solver has already seen.
In Figure~\ref{fig:example}, \textit{``Put a hot bread on the table''} ($\phat = 2/8$) gets a learnability of $0.19$ and a novelty of $1$ for round 1.
Tasks that the solver always completes ($\phat = 8/8$), or never completes ($\phat = 0/8$), \textit{e.g.,} a task that names an object the room does not contain, get 0 reward.

\textbf{Judge update.}
To keep up with the improving solver and its harder tasks, we train the judge $J_k$ by GRPO, bootstrapping from the previous judge $J_{k-1}$.
We take the episodes of the solver $\theta_{k-1}$ on the proposed tasks $\bank_k$ that $J_{k-1}$ judges as successes, and build a failure from each success by removing steps or replacing them with wrong actions.
We train both judgments: the judge is rewarded when it correctly \textit{(i)} judges the success or failure, or \textit{(ii)} ranks which episode gets further. We train on a mix of both kinds of examples.
In Figure~\ref{fig:example}, removing the heating from the success $\tau_1$ gives the failure $\tau_3$.
The judge is rewarded for each correct judgment: $\tau_1$ a success, $\tau_3$ a failure, and $\tau_1 \succ \tau_3$ in progress.

\section{Experiments}
\label{sec:experiments}

\subsection{Setup}
\label{sec:setup}

\begin{table*}[t]
\centering
\caption{Success rate (\%) of multi-step agents. Seen/unseen: two official ALFWorld and ScienceWorld splits. With supervision: labelled training data in context (ICL) or RL (GRPO). \method{} uses no labelled task, verifier or stronger teacher. \textbf{Bold}: best without supervision.
}
\vspace{-5pt}
\label{tab:agents}
\small
\setlength{\tabcolsep}{5pt}
\begin{adjustbox}{max width=\linewidth}  %
\begin{tabular}{@{}lcccccccccc@{}}
\toprule
 & \multicolumn{4}{c}{\textbf{ALFWorld}} & \multicolumn{4}{c}{\textbf{ScienceWorld}} & \multicolumn{2}{c}{\textbf{WebShop}} \\
\cmidrule(lr){2-5} \cmidrule(lr){6-9} \cmidrule(lr){10-11}
 & \multicolumn{2}{c}{4B} & \multicolumn{2}{c}{8B} & \multicolumn{2}{c}{4B} & \multicolumn{2}{c}{8B} & 4B & 8B \\
\cmidrule(lr){2-3} \cmidrule(lr){4-5} \cmidrule(lr){6-7} \cmidrule(lr){8-9}
\textbf{Method} & \textit{seen} & \textit{unseen} & \textit{seen} & \textit{unseen} & \textit{seen} & \textit{unseen} & \textit{seen} & \textit{unseen} & & \\
\midrule
\multicolumn{11}{c}{\textit{With supervision}} \\
Base model w/ 2-shot ICL                        & 37.2 & 40.1 & 53.8 & 51.0 & 18.4 & 16.9 & 17.0 & 12.4 & 10.5 & 15.4 \\
\quad \quad w/ 4-shot ICL                        & 40.1 & 44.9 & 57.1 & 52.7 & 19.8 & 18.0 & 19.3 & 14.3 & 12.0 & 13.7 \\
\quad \quad w/ 8-shot ICL                        & 44.3 & 51.4 & 60.7 & 55.2 & 19.5 & 18.6 & 20.8 & 18.3 & 14.4 & 16.0 \\
GRPO w/ full training set     & 93.2 & 90.5 & 87.6 & 86.1 & 35.1 & 33.3 & 41.2 & 37.1 & 72.3 & 75.0 \\
\midrule
\multicolumn{11}{c}{\textit{Without supervision}} \\
Base model (zero-shot)            & 30.9 & 26.9 & 36.4 & 33.8 & 18.7 & 17.0 & 17.5 & 15.8 & 2.2 & 4.1 \\
R-Zero                            & 31.4 & 37.6 & 61.7 & 55.2 & 17.5 & 16.7 & 17.8 & 17.4 & 1.8 & 1.6 \\
Self-Challenging                  & 74.3 & 66.2 & 81.4 & 83.1 & 14.8 & 14.0 & 21.4 & 18.0 & 34.8 & 41.4 \\
\textbf{\method{}}                       & \textbf{90.0} & \textbf{92.5} & \textbf{93.3} & \textbf{94.0} & \textbf{37.0} & \textbf{32.4} & \textbf{35.8} & \textbf{33.9} & \textbf{69.5} & \textbf{67.4} \\
\bottomrule
\end{tabular}
\end{adjustbox}
\end{table*}

\begin{table*}[t]
\centering
\vspace{-5pt}
\caption{Exact match (\%) on four multi-hop SearchQA benchmarks. Avg.: mean over the four. With supervision: labelled examples in the prompt (ICL) or a labelled training set (Search-R1). Search-R1, SQLM, Dr.~Zero and $\pi$-Play as reported by \citet{zhang2026piplay}, and Dr.~Free as reported by \citet{qian2026drfree}. \textbf{Bold}: best without supervision.}
\vspace{-5pt}
\label{tab:qa}
\small
\setlength{\tabcolsep}{5pt}
\begin{adjustbox}{max width=\linewidth}  %
\begin{tabular}{@{}lcccccccccc@{}}
\toprule
 & \multicolumn{2}{c}{\textbf{HotpotQA}} & \multicolumn{2}{c}{\textbf{2Wiki}} & \multicolumn{2}{c}{\textbf{MuSiQue}} & \multicolumn{2}{c}{\textbf{Bamboogle}} & \multicolumn{2}{c}{\textbf{Avg.}} \\
\cmidrule(lr){2-3} \cmidrule(lr){4-5} \cmidrule(lr){6-7} \cmidrule(lr){8-9} \cmidrule(lr){10-11}
\textbf{Method} & 4B & 8B & 4B & 8B & 4B & 8B & 4B & 8B & 4B & 8B \\
\midrule
\multicolumn{11}{c}{\textit{With supervision}} \\
Base model w/ 2-shot ICL & 32.0 & 29.5 & 28.9 & 26.4 & 10.1 & 7.9 & 43.2 & 28.0 & 28.5 & 22.9 \\
\quad \quad w/ 4-shot ICL & 32.3 & 30.0 & 29.1 & 26.9 & 10.1 & 7.5 & 40.8 & 20.0 & 28.1 & 21.1 \\
\quad \quad w/ 8-shot ICL & 32.0 & 28.3 & 29.1 & 22.5 & 9.4 & 6.7 & 40.8 & 21.6 & 27.8 & 19.8 \\
Search-R1 & 34.9 & 32.0 & 24.8 & 27.8 & 12.9 & 9.8 & 50.0 & 37.6 & 30.6 & 26.8 \\
\midrule
\multicolumn{11}{c}{\textit{Without supervision}} \\
Base model & 28.7 & 25.1 & 26.5 & 20.8 & 9.7 & 6.4 & 36.3 & 19.2 & 25.3 & 17.9 \\
SQLM & 34.1 & 33.1 & 27.3 & 31.7 & 10.2 & 9.9 & 35.2 & 32.0 & 26.7 & 26.7 \\
Dr.~Zero & 38.4 & 36.6 & 29.8 & 34.8 & 14.4 & 13.1 & 36.8 & 40.0 & 29.8 & 31.1 \\
Dr.~Free & 38.4 & \textbf{40.3} & 41.1 & \textbf{46.5} & 15.5 & 16.6 & 41.6 & 45.6 & 34.1 & 37.2 \\
$\pi$-Play & 38.5 & 38.9 & 32.3 & 34.2 & 13.4 & 12.4 & 44.0 & 40.0 & 32.0 & 31.4 \\
\textbf{\method{}} & \textbf{41.0} & 40.2 & \textbf{44.4} & 44.3 & \textbf{20.4} & \textbf{19.4} & \textbf{45.6} & \textbf{47.2} & \textbf{37.9} & \textbf{37.8} \\
\bottomrule
\end{tabular}
\end{adjustbox}
\end{table*}

\textbf{Domains.}
We experiment on seven benchmarks in four domains. Three are simulated agent environments: ALFWorld \citep{shridhar2020alfworld}, ScienceWorld \citep{wang2022scienceworld} and WebShop \citep{yao2022webshop}. The other four are multi-hop SearchQA benchmarks: HotpotQA \citep{yang2018hotpotqa}, 2WikiMultiHopQA (2Wiki) \citep{ho2020twowiki}, MuSiQue \citep{trivedi2022musique} and Bamboogle \citep{press2023bamboogle}.
The solver in SearchQA answers with up to 5 searches over a local Wikipedia corpus \citep{karpukhin2020dpr} with an E5 retriever \citep{wang2022e5}, as in Dr.~Zero \citep{yue2026drzero}. 
In every domain, \method{} uses only the environment of the benchmark with no labelled task: households in ALFWorld, lab scenes in ScienceWorld, a web shop in WebShop and Wikipedia documents in SearchQA (\S\ref{sec:problem}, Appendix~\ref{app:domains}).

\textbf{Settings.}
We experiment with two instruction-tuned models: {Qwen3-4B-Instruct-2507} and {Qwen3-8B} \citep{yang2025qwen3}, denoted as 4B and 8B.
The solver runs $G = 8$ episodes per task (5 in SearchQA) and trains for 50 steps per round, for $K = 5$ rounds in ALFWorld and ScienceWorld, 4 in WebShop and 3 in SearchQA.
Every trained solver in a domain uses the same number of solver steps.
Appendix~\ref{app:domains} details each domain and the training.

\textbf{Baselines.}
The base model $\theta_0$ runs zero-shot or with 2, 4 or 8 expert demonstrations of the training set (ICL).
GRPO on the full training set takes the success verifier of every task of $\dtrain$, a supervision that \method{} does not use, so it is a reference rather than a fair comparison.
Two parametric self-improvement baselines: R-Zero \citep{huang2025rzero} uses the majority vote over the solver's episodes as the reward, and in Self-Challenging \citep{zhou2025selfchallenging}, the proposer writes a verifier with each task.
We adapt both to the three simulated agent environments with the same base model and solver steps (Appendix~\ref{app:baselines}).
In SearchQA, we compare with Search-R1 \citep{jin2025search}, which trains on labelled questions, and with the data-free SQLM \citep{chen2025sqlm}, Dr.~Zero \citep{yue2026drzero} and $\pi$-Play \citep{zhang2026piplay}, reported by \citet{zhang2026piplay}, and Dr.~Free \citep{qian2026drfree}, reported by its authors. Like \method{}, the data-free methods train without labelled questions.

\textbf{Evaluation.}
We report success rate (\%) in the three simulated agent environments and greedy exact match (EM) in SearchQA.
We follow the official evaluation: 3 episodes per test task on the seen and unseen splits of ALFWorld and ScienceWorld, and one episode per WebShop test task. ScienceWorld averages the success over its 30 task types.
No test task enters training. Variance is in Appendix~\ref{app:multiseed}.

\subsection{Main results}
\label{sec:main}

\textbf{Without any supervision, \method{} approaches the performance of GRPO on the full training set.}
\method{} takes the base model from a weak start to results close to GRPO, which trains on thousands of labelled tasks (Table~\ref{tab:agents}). \method{} surpasses methods trained with supervision in ALFWorld (unseen split) and ScienceWorld (4B, seen). It approaches GRPO with full training data in ScienceWorld (8B), which has 30 task types, and WebShop, where the base model barely succeeds.
This shows that the tasks the agent proposes itself, graded by the co-evolving judge, can train an agent nearly as well as a labelled training set.
The prior parametric self-improvement methods without a judge stay significantly below \method{} in all three environments, by 11 to 68 points at both model scales. Both methods end below the base model in ScienceWorld (4B). This indicates that without a judge or a dense reward signal, it is hard for the solver model to learn from the self-proposed tasks (\S\ref{sec:ablation}).

\begin{figure*}[t]
\centering
\includegraphics[width=\linewidth]{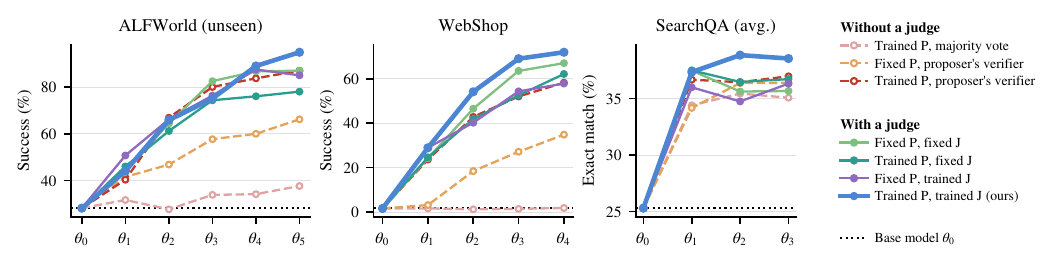}
\vspace{-20pt}
\caption{Ablations of the judge and the co-evolution: test results of the solver $\theta_k$ after each round $k$ in ALFWorld, WebShop and SearchQA (averaged). Without a judge (dashed), the reward is the proposer's verifier \citep{zhou2025selfchallenging} or the solver's majority vote \citep{huang2025rzero,chen2025sqlm}. With a judge (solid), the proposer and the judge either train every round or stay fixed at $\theta_0$.
}
\label{fig:abl_rounds}
\end{figure*}

\textbf{\method{} exceeds both baselines with supervision and other data-free methods on multi-hop SearchQA.}
On the four multi-hop benchmarks over Wikipedia (Table~\ref{tab:qa}), \method{} has the highest average EM among the data-free methods with both model sizes, leading by up to 11.2 points. It also exceeds Search-R1, which trains on labelled questions.
With 4B it is the best data-free method on every benchmark, with the largest lead on MuSiQue by 4.9 to 10.2 points, whose questions need up to four hops. This indicates that the solver learns multi-hop question answering from its self-proposed tasks at the capability boundary with the signal from its own judgment.

\section{Analysis}
\label{sec:analysis}

We ablate the judge model and co-evolution in \method{} (\S\ref{sec:ablation}), study the solver's capability boundary expansion across rounds (\S\ref{sec:boundary}), and discuss the training signal (\S\ref{sec:conditions}).

\subsection{Ablations of the Judge and Co-evolution}
\label{sec:ablation}

Without a judge, the solver reward is the proposer's verifier \citep{zhou2025selfchallenging} or the majority vote over episodes \citep{huang2025rzero}. A \emph{fixed} role keeps the weights of $\theta_0$ in each round.
Other settings are the same. Figure~\ref{fig:abl_rounds} shows results across rounds on ALFWorld, WebShop and SearchQA.

\textbf{Judge matters in multi-step environments.}
Without a judge, the loop stays below \method{} in every tested domain (dashed lines).
The judge reads what the environment replied, while the proposer's verifier only checks what the proposer anticipated. It also tells which episode gets further, a denser signal for long episodes. 
Majority vote is the weakest in multi-step tasks, since a weak solver's episodes may fail in the same way, rewarding the common failure.

\textbf{Judge needs to co-evolve with other roles.}
Even a fixed judge improves the solver, but training the proposer or the judge alone does not add to it: in ALFWorld and WebShop, it ends below keeping both at $\theta_0$.
The trained role outgrows the fixed one: a trained proposer writes harder tasks than a fixed judge can grade, and a trained judge gets few hard tasks from a fixed proposer.
Trained together, the proposer moves to harder tasks and the judge learns to grade them (\S\ref{sec:conditions}).
Our full loop starts close to or below the runs with a fixed role, but keeps gaining after they level off and ends highest in all three domains.

\begin{figure*}[t]
  \centering
  \includegraphics[width=\textwidth]{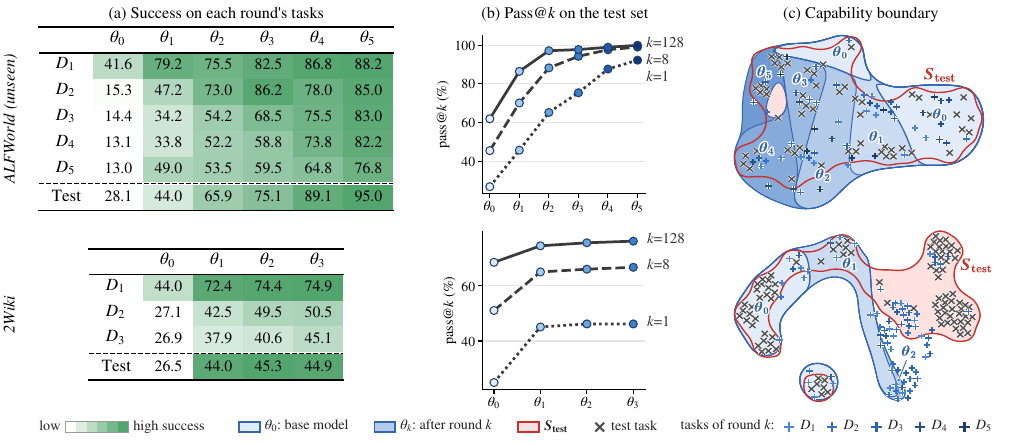}
    \vspace{-18pt}
  \caption{The capability boundary across rounds (4B) in ALFWorld and 2Wiki. \textbf{(a)} Success (\%) of each solver on the training tasks $D_k$ of each round $k$, and on the test set. Darker green: higher success, scaled per row. \textbf{(b)} Pass@$k$ (\%) of the solver across rounds. \textbf{(c)} The region of each solver on a map of real tasks. Nearby tasks have similar descriptions. A region marks where the solver completes the nearby tasks. We plot a sample of the tasks ($\times$: test tasks, unseen by every role, $+$: proposed tasks). Deeper colour denotes later rounds.}
  \vspace{-8pt}
  \label{fig:boundary}
\end{figure*}

\subsection{The Expansion of Capability Boundary}
\label{sec:boundary}
Test success alone does not show where the solver gains. Does it learn new capabilities, or only master what it already covers?
We follow the boundary across rounds with three views in Figure~\ref{fig:boundary} (ALFWorld, 2Wiki, more in Appendix~\ref{app:rounds}).

\textbf{The co-evolution builds its own curriculum.}
Each row of Figure~\ref{fig:boundary}a is the tasks $D_k$ that train the solver $\theta_{k-1}$ at round $k$. Each column is a solver $\theta_k$.
We score each solver on these tasks with the official engine in ALFWorld and by exact match with the proposed question's answer in 2Wiki. Neither \method{} nor the baselines without supervision train with these checks, since they do not cover every task a proposer may write and most environments lack them. They serve only as a reference here.
We find that in each round, the solver learns from its new tasks. In ALFWorld, training $\theta_1$ on $D_2$ raises its success on $D_2$ from 47\% to 73\% ($\theta_2$).
On previous tasks ($D_1$ to $D_4$), $\theta_5$ still achieves at least 82\% success, although no later round trains on them again, so the boundary expands without forgetting.
From the $\theta_0$ column, we observe that it completes 42\% of $D_1$ but only 15\% of $D_2$, with success edging down to 13\% by $D_5$. This shows that the proposed tasks become harder, most after the first round.
Without any labelled task, the loop thus finds tasks of the right difficulty in each round, forming a natural curriculum.

\textbf{The gain is not bare sharpening.}
A higher success can come from sharpening the distribution of $\theta_0$ \citep{yue2025does}.
We study pass@$k$ in Figure~\ref{fig:boundary}b, where each line fixes $k$ and each point is the solver of one round.
We find that pass@128 still rises with the rounds, where almost every ALFWorld test task that $\theta_0$ never completes becomes solvable across rounds.
This shows that the solver learns tasks that $\theta_0$ could not solve, rather than only solving its tasks more often.
The lines lie further apart in 2Wiki, since $\theta_0$ might see Wikipedia in pretraining \citep{jin2025disentangling} to answer some questions at large $k$. But \method{} still raises pass@$k$ across rounds, most in the first round.

\textbf{The boundary grows with the proposed tasks, without any knowledge of $\stest$.}
Figure~\ref{fig:boundary}c illustrates the conceptual Figure~\ref{fig:overview}a with real tasks: it sketches the capability boundary (\S\ref{sec:problem}) of the solver $\theta_k$ of each round on a map of tasks, where nearby tasks have similar descriptions.
$\times$ and $+$ denote a test and a proposed task sample, respectively. The red line outlines the testing problem space $\stest$.
The blue region of $\theta_k$ covers the parts of the map where $\theta_k$ completes the nearby tasks.
We find that each darker region adds to the previous one and shows which kinds of tasks each round adds, with smaller gains in later rounds.
Moreover, the solver learns tasks both inside and outside $\stest$: there is a natural overlap of $\times$ and $+$ tasks, but the blue region grows beyond the red line, over tasks that the proposer finds without seeing any test task. The solver does not learn every proposed task: some $+$ stay outside the blue regions.
Appendix~\ref{app:cases} gives examples of tasks.

\subsection{Discussion: Training Signal across Rounds}
\label{sec:conditions}
The solver learns well across rounds when the proposer finds learnable tasks and the judge grades them correctly.
We study the proposer and the judge in ALFWorld with the official engine as in \S\ref{sec:boundary} (Table~\ref{tab:signal}).
\begin{table}[t]
\centering
\caption{The training signal across rounds in ALFWorld, checked by the official engine, which \method{} never uses. {\textit{Proposer}}: share (\%) of tasks in round $k$ that $\theta_{k-1}$ completes in some but not all episodes (learnable) or in none (unsolved), and $\theta_0$ success (\%) on $D_k$ (lower: harder tasks). {\textit{Judge}}: balanced accuracy (\%, the mean of the accuracies on successful and failed episodes) of the success judgment of the judge $J_{k-1}$ that round $k$ uses, on these episodes.}
\vspace{-5pt}
\small
\setlength{\tabcolsep}{6pt}
\begin{tabular}{@{}ccccc@{}}
\toprule
& \multicolumn{3}{c}{Proposer} & Judge \\
\cmidrule(lr){2-4}\cmidrule(lr){5-5}
Round $k$ & Learnable & Unsolved & $\theta_0$ success & Accuracy \\
\midrule
1 & 29.3 & 61.7 & 41.6 & 90.6 \\
2 & 43.7 & 42.7 & 15.3 & 94.2 \\
3 & 44.7 & 24.7 & 14.4 & 94.1 \\
4 & 36.3 & 14.0 & 13.1 & 97.1 \\
5 & 39.7 & 15.0 & 13.0 & 96.8 \\
\bottomrule
\end{tabular}
\label{tab:signal}
\vspace{-12pt}
\end{table}

\textbf{The proposed tasks keep pace with the solver.}
We run each proposed task for 8 episodes with the previous solver $\theta_{k-1}$. We call a task \textit{unsolved} if $\theta_{k-1}$ completes none of the episodes, and \textit{learnable} if it completes some but not all. A learnable task sits at the solver's capability boundary: it is neither too easy nor too hard, and because its episodes have different outcomes, it provides a learning signal.
For the first three rounds, the learnable share rises and the unsolved share falls. Even though the solver improves every round, more of the proposed tasks fall at its new boundary and fewer beyond its reach.
The tasks also get harder: the initial solver $\theta_0$ completes far fewer of the training tasks $D_k$ from later rounds than of those from round 1 (see Table~\ref{tab:round_examples} for examples).
Together, these trends suggest that the proposer produces a curriculum that grows with the solver, without any external guidance.

\textbf{The judge stays accurate as the tasks get harder.}
The judge labels each episode as a success or failure with a balanced accuracy above 90\% in round 1, where $\theta_0$ completes few of its episodes, and above 94\% in later rounds, where tasks are harder.
Although each judge is bootstrapped from its predecessor, with no given supervision, it still improves instead of drifting.

\textbf{The gain diminishes in later rounds.}
In rounds 4 and 5, the unsolved share levels off near 15\% and the learnable share stays below its round-3 peak. The solver now completes about half of the proposed tasks in all 8 episodes, which leaves fewer learnable tasks each round. Test success still rises in the last round, but by less (Figure~\ref{fig:boundary}a).
As the solver gets stronger, the proposer reaches the solver's capability boundary less often, because most proposed tasks are already within the solver's reach.
This explains the diminishing returns in later rounds, and it could serve as a simple stopping signal that needs no labelled data, which we leave to future work.

\section{Conclusion}
\label{sec:conclusion}
We study how a language agent improves its own weights in a new environment, without labelled tasks, a given verifier or a teacher model. In agentic environments, an outcome signal tells the solver little about a long episode.
We propose \method{}, a co-evolving system where one base model initializes a proposer, a solver and a judge. The judge decides which episodes succeed and which makes more progress, which gives the solver a dense reward.
Without any supervision, \method{} approaches GRPO on the full training set in ALFWorld, ScienceWorld and WebShop.
On four multi-hop SearchQA benchmarks, \method{} reaches the highest average exact match among data-free methods.
The ablations show that a judge matters in multi-step environments, and that the proposer and the judge should co-evolve in the system.
Across rounds, the loop builds its own curriculum. The tasks become harder, the solver keeps what earlier rounds teach and the last solver has a higher pass@$k$ than the base model at every $k$. The solver thus learns tasks at its capability boundary, beyond the test tasks.
An environment alone, with no supervision, can be enough for an agent to improve itself. How far it goes depends on how well it keeps challenging itself at the capability boundary.

\section*{Limitations}
\method{} needs a base model that completes some tasks. The first judge model bootstraps from the episodes of $\theta_0$. In an environment where $\theta_0$ never succeeds, \method{} has nothing to start from.
Without any supervision, \method{} improves the base model substantially and approaches GRPO on the full training set, but its gains shrink after a few rounds, as the proposer finds fewer learnable tasks for a stronger solver.
A proposer that targets the skills that the solver lacks, rather than more tasks of the kinds that it already completes, is a natural direction for future work.
\method{} keeps three roles, each initialized from the same base model and trained with its own signal. Combining them into one larger model that learns all three jointly is a promising future direction.

\section*{Impact Statement}
This work trains models that write their own training tasks and rewards.
Such loops can amplify an error of the judge, so we measure the judge against the official engine of the environment, which no training stage reads (Table~\ref{tab:signal}).
All environments and benchmarks are public research resources, used under their licenses.
No human subjects took part, and no personal data was collected.

\bibliography{custom}

\begin{thebibliography}{82}
\providecommand{\natexlab}[1]{#1}
\providecommand{\url}[1]{\texttt{#1}}
\expandafter\ifx\csname urlstyle\endcsname\relax
  \providecommand{\doi}[1]{doi: #1}\else
  \providecommand{\doi}{doi: \begingroup \urlstyle{rm}\Url}\fi

\bibitem[Agrawal et~al.(2025)Agrawal, Tan, Soylu, Ziems, Khare, Opsahl-Ong,
  Singhvi, Shandilya, Ryan, Jiang, et~al.]{agrawal2025gepa}
Agrawal, L.~A., Tan, S., Soylu, D., Ziems, N., Khare, R., Opsahl-Ong, K.,
  Singhvi, A., Shandilya, H., Ryan, M.~J., Jiang, M., et~al.
\newblock {GEPA: Reflective Prompt Evolution Can Outperform Reinforcement
  Learning}.
\newblock \emph{arXiv preprint arXiv:2507.19457}, 2025.

\bibitem[An et~al.(2025)An, Yang, Li, Lu, Cheng, Si, Wang, Zhao, Cao, Lin,
  Rajmohan, Zhang, and Chang]{an2025thread}
An, K., Yang, F., Li, L., Lu, J., Cheng, S., Si, S., Wang, L., Zhao, P., Cao,
  L., Lin, Q., Rajmohan, S., Zhang, D., and Chang, B.
\newblock {Thread: A Logic-Based Data Organization Paradigm for How-To Question
  Answering with Retrieval Augmented Generation}.
\newblock In \emph{Proceedings of the 2025 Conference on Empirical Methods in
  Natural Language Processing (EMNLP)}, 2025.

\bibitem[Bae et~al.(2025)Bae, Hong, Lee, Kim, Nam, and Kwak]{bae2025online}
Bae, S., Hong, J., Lee, M.~Y., Kim, H., Nam, J., and Kwak, D.
\newblock {Online Difficulty Filtering for Reasoning Oriented Reinforcement
  Learning}.
\newblock \emph{arXiv preprint arXiv:2504.03380}, 2025.

\bibitem[Chen et~al.(2025{\natexlab{a}})Chen, Prabhudesai, Fragkiadaki, Liu,
  and Pathak]{chen2025sqlm}
Chen, L., Prabhudesai, M., Fragkiadaki, K., Liu, H., and Pathak, D.
\newblock {Self-Questioning Language Models}.
\newblock \emph{arXiv preprint arXiv:2508.03682}, 2025{\natexlab{a}}.

\bibitem[Chen et~al.(2021)Chen, Tworek, Jun, Yuan, Pinto, Kaplan, Edwards,
  Burda, Joseph, Brockman, et~al.]{chen2021codex}
Chen, M., Tworek, J., Jun, H., Yuan, Q., Pinto, H.~P. d.~O., Kaplan, J.,
  Edwards, H., Burda, Y., Joseph, N., Brockman, G., et~al.
\newblock {Evaluating Large Language Models Trained on Code}.
\newblock \emph{arXiv preprint arXiv:2107.03374}, 2021.

\bibitem[Chen et~al.(2026)Chen, Wang, and Qu]{chen2026recursive}
Chen, M., Wang, L., and Qu, B.
\newblock {Recursive Self-Improvement in AI: From Bounded Self-Refinement to
  Autonomous Research Loops}.
\newblock \emph{arXiv preprint arXiv:2607.07663}, 2026.

\bibitem[Chen et~al.(2025{\natexlab{b}})Chen, Wang, Zhu, Yu, Feng, Zhang,
  Patwary, and You]{chen2025multiagent}
Chen, Y., Wang, Y., Zhu, S., Yu, H., Feng, T., Zhang, M., Patwary, M., and You,
  J.
\newblock {Multi-Agent Evolve: LLM Self-Improve through Co-evolution}.
\newblock \emph{arXiv preprint arXiv:2510.23595}, 2025{\natexlab{b}}.

\bibitem[Cheng et~al.(2024)Cheng, Pan, Yin, Wang, and Wang]{cheng2024interplay}
Cheng, S., Pan, L., Yin, X., Wang, X., and Wang, W.~Y.
\newblock {Understanding the Interplay between Parametric and Contextual
  Knowledge for Large Language Models}.
\newblock \emph{arXiv preprint arXiv:2410.08414}, 2024.

\bibitem[Cheng et~al.(2025{\natexlab{a}})Cheng, Li, Huang, Yin, and
  Zou]{cheng2025derl}
Cheng, S., Li, T., Huang, X., Yin, X., and Zou, D.
\newblock Dual-evolving reinforcement learning for automated reward design.
\newblock \emph{arXiv preprint arXiv:2512.13399}, 2025{\natexlab{a}}.

\bibitem[Cheng et~al.(2025{\natexlab{b}})Cheng, Yin, Zhou, Li, Wang, Pan, Wang,
  and Zhong]{cheng2025atomic}
Cheng, S., Yin, X., Zhou, R., Li, Y., Wang, X., Pan, L., Wang, W.~Y., and
  Zhong, V.
\newblock Atomic skills are the prerequisite: When reinforcement learning
  synthesizes compositional reasoning, and when it only amplifies.
\newblock \emph{arXiv preprint arXiv:2512.01970}, 2025{\natexlab{b}}.

\bibitem[Cheng et~al.(2026)Cheng, Yin, Sun, Li, Zhou, Jian, and
  Zhong]{cheng2026x}
Cheng, S., Yin, X., Sun, Z., Li, Y., Zhou, R., Jian, X., and Zhong, V.
\newblock X-tree: Tokenizing reusable experience for efficient agent
  generalization.
\newblock \emph{arXiv preprint arXiv:2609.32993}, 2026.

\bibitem[Fang et~al.(2025)Fang, Liu, Zhou, Zhang, Zheng, Chen, Song, and
  Tao]{fang2025serl}
Fang, W., Liu, S., Zhou, Y., Zhang, K., Zheng, T., Chen, K., Song, M., and Tao,
  D.
\newblock {SeRL: Self-Play Reinforcement Learning for Large Language Models
  with Limited Data}.
\newblock \emph{arXiv preprint arXiv:2505.20347}, 2025.

\bibitem[Feng et~al.(2025)]{feng2025gigpo}
Feng, L. et~al.
\newblock Group-in-group policy optimization for llm agent training.
\newblock \emph{arXiv preprint arXiv:2505.10978}, 2025.
\newblock NeurIPS 2025.

\bibitem[Foster et~al.(2025)Foster, Sims, Forkel, Fellows, and
  Foerster]{foster2025learnability}
Foster, T., Sims, A., Forkel, J., Fellows, M., and Foerster, J.
\newblock {Learning to Reason at the Frontier of Learnability}.
\newblock \emph{arXiv preprint arXiv:2502.12272}, 2025.

\bibitem[Fu et~al.(2026)Fu, Li, Ai, Wu, Wu, Zhao, Wang, He, and
  Wang]{fu2026sesa}
Fu, Z., Li, Z., Ai, Q., Wu, H., Wu, M., Zhao, C., Wang, A., He, G., and Wang,
  C.
\newblock {Self-Play Meets Skill Evolution: Self-Evolving Search Agents that
  Pose, Solve, and Remember}.
\newblock \emph{arXiv preprint arXiv:2607.29468}, 2026.

\bibitem[Ho et~al.(2020)Ho, Nguyen, Sugawara, and Aizawa]{ho2020twowiki}
Ho, X., Nguyen, A.-K.~D., Sugawara, S., and Aizawa, A.
\newblock {Constructing A Multi-hop QA Dataset for Comprehensive Evaluation of
  Reasoning Steps}.
\newblock In \emph{Proceedings of the 28th International Conference on
  Computational Linguistics}, 2020.

\bibitem[Huang et~al.(2025)Huang, Yu, Wang, Zhang, Li, Li, Huang, Mi, and
  Yu]{huang2025rzero}
Huang, C., Yu, W., Wang, X., Zhang, H., Li, Z., Li, R., Huang, J., Mi, H., and
  Yu, D.
\newblock {R-Zero: Self-Evolving Reasoning LLM from Zero Data}.
\newblock \emph{arXiv preprint arXiv:2508.05004}, 2025.

\bibitem[Huang et~al.(2024)Huang, Shen, Huang, Cheng, Wang, and
  Qu]{huang2024targa}
Huang, X., Shen, J., Huang, S., Cheng, S., Wang, X., and Qu, Y.
\newblock {TARGA: Targeted Synthetic Data Generation for Practical Reasoning
  over Structured Data}.
\newblock \emph{arXiv preprint arXiv:2412.19544}, 2024.

\bibitem[H{\"u}botter et~al.(2026)H{\"u}botter, L{\"u}beck, Behric, Baumann,
  Bagatella, Marta, Hakimi, Shenfeld, Kleine~Buening, Guestrin,
  et~al.]{hubotter2026sdpo}
H{\"u}botter, J., L{\"u}beck, F., Behric, L., Baumann, A., Bagatella, M.,
  Marta, D., Hakimi, I., Shenfeld, I., Kleine~Buening, T., Guestrin, C., et~al.
\newblock {Reinforcement Learning via Self-Distillation}.
\newblock \emph{arXiv preprint arXiv:2601.20802}, 2026.

\bibitem[Jin et~al.(2025{\natexlab{a}})Jin, Zeng, Yue, Yoon, Arik, Wang,
  Zamani, and Han]{jin2025search}
Jin, B., Zeng, H., Yue, Z., Yoon, J., Arik, S., Wang, D., Zamani, H., and Han,
  J.
\newblock {Search-R1}: Training {LLMs} to reason and leverage search engines
  with reinforcement learning.
\newblock \emph{arXiv preprint arXiv:2503.09516}, 2025{\natexlab{a}}.

\bibitem[Jin et~al.(2025{\natexlab{b}})Jin, Luo, Cheng, Wang, Hua, Tang, Wang,
  and Zhang]{jin2025disentangling}
Jin, M., Luo, W., Cheng, S., Wang, X., Hua, W., Tang, R., Wang, W.~Y., and
  Zhang, Y.
\newblock {Disentangling Memory and Reasoning Ability in Large Language
  Models}.
\newblock In \emph{Proceedings of the 63rd Annual Meeting of the Association
  for Computational Linguistics (ACL)}, 2025{\natexlab{b}}.

\bibitem[Karpathy(2026)]{karpathy2026autoresearch}
Karpathy, A.
\newblock {autoresearch: AI agents running research on single-GPU nanochat
  training automatically}.
\newblock \url{https://github.com/karpathy/autoresearch}, 2026.

\bibitem[Karpukhin et~al.(2020)Karpukhin, O{\u{g}}uz, Min, Lewis, Wu, Edunov,
  Chen, and Yih]{karpukhin2020dpr}
Karpukhin, V., O{\u{g}}uz, B., Min, S., Lewis, P., Wu, L., Edunov, S., Chen,
  D., and Yih, W.-t.
\newblock {Dense Passage Retrieval for Open-Domain Question Answering}.
\newblock In \emph{Proceedings of the 2020 Conference on Empirical Methods in
  Natural Language Processing}, 2020.

\bibitem[Kuba et~al.(2025)Kuba, Gu, Ma, Tian, Mohan, and Chen]{kuba2025lsp}
Kuba, J.~G., Gu, M., Ma, Q., Tian, Y., Mohan, V., and Chen, J.
\newblock {Language Self-Play For Data-Free Training}.
\newblock \emph{arXiv preprint arXiv:2509.07414}, 2025.

\bibitem[Lee et~al.(2026)Lee, Nair, Zhang, Lee, Khattab, and
  Finn]{lee2026metaharness}
Lee, Y., Nair, R., Zhang, Q., Lee, K., Khattab, O., and Finn, C.
\newblock {Meta-Harness: End-to-End Optimization of Model Harnesses}.
\newblock \emph{arXiv preprint arXiv:2603.28052}, 2026.

\bibitem[Lehman \& Stanley(2011)Lehman and Stanley]{lehman2011abandoning}
Lehman, J. and Stanley, K.~O.
\newblock Abandoning objectives: Evolution through the search for novelty
  alone.
\newblock \emph{Evolutionary Computation}, 19\penalty0 (2):\penalty0 189--223,
  2011.

\bibitem[Lewis et~al.(2017)Lewis, Yarats, Dauphin, Parikh, and
  Batra]{lewis2017deal}
Lewis, M., Yarats, D., Dauphin, Y.~N., Parikh, D., and Batra, D.
\newblock {Deal or No Deal? End-to-End Learning for Negotiation Dialogues}.
\newblock In \emph{Proceedings of the 2017 Conference on Empirical Methods in
  Natural Language Processing (EMNLP)}, 2017.

\bibitem[Li et~al.(2026{\natexlab{a}})Li, He, Wang, Zhang, Liu, Zhang, Yao,
  Fang, Guo, and Wang]{li2026rdiverse}
Li, G., He, J., Wang, S., Zhang, D., Liu, R., Zhang, R., Yao, Z., Fang, J.,
  Guo, H., and Wang, J.
\newblock {R-Diverse: Mitigating Diversity Illusion in Self-Play LLM Training}.
\newblock \emph{arXiv preprint arXiv:2602.13103}, 2026{\natexlab{a}}.

\bibitem[Li et~al.(2026{\natexlab{b}})Li, Huang, Huang, Cai, Gao, Yang, and
  Huang]{li2026rquest}
Li, J., Huang, C., Huang, L., Cai, D., Gao, S., Yang, Y., and Huang, J.
\newblock {Questioning the Questions: Sustaining Self-Evolution in Reasoning
  Models}.
\newblock \emph{arXiv preprint arXiv:2610.04299}, 2026{\natexlab{b}}.

\bibitem[Liu et~al.(2025)Liu, Jin, Kim, Yuan, Zhao, Kulikov, Li, Sukhbaatar,
  Lanchantin, and Weston]{liu2025spice}
Liu, B., Jin, C., Kim, S., Yuan, W., Zhao, W., Kulikov, I., Li, X., Sukhbaatar,
  S., Lanchantin, J., and Weston, J.
\newblock {SPICE: Self-Play In Corpus Environments Improves Reasoning}.
\newblock \emph{arXiv preprint arXiv:2510.24684}, 2025.

\bibitem[Liu et~al.(2026{\natexlab{a}})Liu, Yu, Jiang, Qu, Zhao, Liu, Kim,
  Zhou, Kim, Ren, et~al.]{liu2026spade}
Liu, B., Yu, S., Jiang, Y., Qu, A., Zhao, A., Liu, Z., Kim, J., Zhou, Z., Kim,
  S., Ren, T., et~al.
\newblock {SPADE: Self-Play in Adaptive Synthetic Executable Environments}.
\newblock \emph{arXiv preprint arXiv:2608.19197}, 2026{\natexlab{a}}.

\bibitem[Liu et~al.(2026{\natexlab{b}})Liu, Belli, Major, Behboodi, and
  Orekondy]{liu2026explorerzero}
Liu, T., Belli, D., Major, B., Behboodi, A., and Orekondy, T.
\newblock {Explorer-Zero: Improving Self-Play for Long-Horizon Tasks with
  Decomposable Verifiable Rewards}.
\newblock \emph{arXiv preprint arXiv:2610.19868}, 2026{\natexlab{b}}.

\bibitem[Lu et~al.(2024)Lu, Lu, Lange, Foerster, Clune, and
  Ha]{lu2024aiscientist}
Lu, C., Lu, C., Lange, R.~T., Foerster, J., Clune, J., and Ha, D.
\newblock {The AI Scientist: Towards Fully Automated Open-Ended Scientific
  Discovery}.
\newblock \emph{arXiv preprint arXiv:2408.06292}, 2024.

\bibitem[Lu et~al.(2025)Lu, Wen, Cheng, Ding, Guo, Xu, Wang, Chen, Jiang, and
  Jiang]{lu2025ssp}
Lu, H., Wen, Y., Cheng, P., Ding, R., Guo, J., Xu, H., Wang, C., Chen, H.,
  Jiang, X., and Jiang, G.
\newblock {Search Self-play: Pushing the Frontier of Agent Capability without
  Supervision}.
\newblock \emph{arXiv preprint arXiv:2510.18821}, 2025.

\bibitem[Lu et~al.(2026)Lu, Yao, Han, Wang, Wu, Gu, Cai, Lu, Xiao, Zhuang, and
  Shen]{lu2026sdar}
Lu, Z., Yao, Z., Han, Z., Wang, Z.-H., Wu, J., Gu, Q., Cai, X., Lu, W., Xiao,
  J., Zhuang, Y., and Shen, Y.
\newblock Self-distilled agentic reinforcement learning.
\newblock \emph{arXiv preprint arXiv:2605.15155}, 2026.

\bibitem[Murty et~al.(2024)Murty, Manning, Shaw, Joshi, and
  Lee]{murty2024bagel}
Murty, S., Manning, C., Shaw, P., Joshi, M., and Lee, K.
\newblock {BAGEL: Bootstrapping Agents by Guiding Exploration with Language}.
\newblock \emph{arXiv preprint arXiv:2403.08140}, 2024.

\bibitem[Novikov et~al.(2025)Novikov, V{\~u}, Eisenberger, Dupont, Huang,
  Wagner, Shirobokov, Kozlovskii, Ruiz, Mehrabian,
  et~al.]{novikov2025alphaevolve}
Novikov, A., V{\~u}, N., Eisenberger, M., Dupont, E., Huang, P.-S., Wagner,
  A.~Z., Shirobokov, S., Kozlovskii, B., Ruiz, F.~J.~R., Mehrabian, A., et~al.
\newblock {AlphaEvolve: A coding agent for scientific and algorithmic
  discovery}.
\newblock \emph{arXiv preprint arXiv:2506.13131}, 2025.

\bibitem[Oudeyer et~al.(2007)Oudeyer, Kaplan, and Hafner]{oudeyer2007intrinsic}
Oudeyer, P.-Y., Kaplan, F., and Hafner, V.~V.
\newblock Intrinsic motivation systems for autonomous mental development.
\newblock \emph{IEEE Transactions on Evolutionary Computation}, 11\penalty0
  (2):\penalty0 265--286, 2007.

\bibitem[Ouyang et~al.(2025)Ouyang, Yan, Hsu, Chen, Jiang, Wang, Han, Le,
  Daruki, Tang, et~al.]{ouyang2025reasoningbank}
Ouyang, S., Yan, J., Hsu, I.-H., Chen, Y., Jiang, K., Wang, Z., Han, R., Le,
  L.~T., Daruki, S., Tang, X., et~al.
\newblock {ReasoningBank: Scaling Agent Self-Evolving with Reasoning Memory}.
\newblock \emph{arXiv preprint arXiv:2509.25140}, 2025.

\bibitem[Pan et~al.(2024)Pan, Zhang, Tomlin, Zhou, Levine, and
  Suhr]{pan2024autonomous}
Pan, J., Zhang, Y., Tomlin, N., Zhou, Y., Levine, S., and Suhr, A.
\newblock {Autonomous Evaluation and Refinement of Digital Agents}.
\newblock \emph{arXiv preprint arXiv:2404.06474}, 2024.

\bibitem[Press et~al.(2023)Press, Zhang, Min, Schmidt, Smith, and
  Lewis]{press2023bamboogle}
Press, O., Zhang, M., Min, S., Schmidt, L., Smith, N.~A., and Lewis, M.
\newblock {Measuring and Narrowing the Compositionality Gap in Language
  Models}.
\newblock In \emph{Findings of the Association for Computational Linguistics:
  EMNLP 2023}, 2023.

\bibitem[Qi et~al.(2024)Qi, Liu, Iong, Lai, Sun, Zhao, Yang, Yang, Sun, Yao,
  et~al.]{qi2024webrl}
Qi, Z., Liu, X., Iong, I.~L., Lai, H., Sun, X., Zhao, W., Yang, Y., Yang, X.,
  Sun, J., Yao, S., et~al.
\newblock {WebRL: Training LLM Web Agents via Self-Evolving Online Curriculum
  Reinforcement Learning}.
\newblock \emph{arXiv preprint arXiv:2411.02337}, 2024.

\bibitem[Qian et~al.(2026)Qian, Liang, Ma, Ma, Chen, Dai, Mao, Sun, zhao,
  Zhang, et~al.]{qian2026drfree}
Qian, Z., Liang, Z., Ma, Y., Ma, J., Chen, B., Dai, H., Mao, L., Sun, X., zhao,
  T., Zhang, X., et~al.
\newblock {Dr. Free: You Don't Need Difficulty Rewards for Self-Evolving Search
  Agents}.
\newblock \emph{arXiv preprint arXiv:2609.33565}, 2026.

\bibitem[Rank et~al.(2026)Rank, Bhatnagar, Prabhu, Eisenberg, Nguyen, Bethge,
  and Andriushchenko]{rank2026posttrainbench}
Rank, B., Bhatnagar, H., Prabhu, A., Eisenberg, S., Nguyen, K., Bethge, M., and
  Andriushchenko, M.
\newblock {PostTrainBench: Can LLM Agents Automate LLM Post-Training?}
\newblock \emph{arXiv preprint arXiv:2603.08640}, 2026.

\bibitem[Rutherford et~al.(2024)Rutherford, Beukman, Willi, Lacerda, Hawes, and
  Foerster]{rutherford2024noregrets}
Rutherford, A., Beukman, M., Willi, T., Lacerda, B., Hawes, N., and Foerster,
  J.
\newblock {No Regrets: Investigating and Improving Regret Approximations for
  Curriculum Discovery}.
\newblock \emph{arXiv preprint arXiv:2408.15099}, 2024.

\bibitem[Shao et~al.(2024)]{shao2024deepseekmath}
Shao, Z. et~al.
\newblock Deepseekmath: Pushing the limits of mathematical reasoning in open
  language models.
\newblock \emph{arXiv preprint arXiv:2402.03300}, 2024.

\bibitem[Sheng et~al.(2024)]{sheng2024hybridflow}
Sheng, G. et~al.
\newblock Hybridflow: A flexible and efficient rlhf framework.
\newblock \emph{arXiv preprint arXiv:2409.19256}, 2024.

\bibitem[Shridhar et~al.(2021)Shridhar, Yuan, C{\^o}t{\'e}, Bisk, Trischler,
  and Hausknecht]{shridhar2020alfworld}
Shridhar, M., Yuan, X., C{\^o}t{\'e}, M.-A., Bisk, Y., Trischler, A., and
  Hausknecht, M.
\newblock {ALFWorld}: Aligning text and embodied environments for interactive
  learning.
\newblock In \emph{International Conference on Learning Representations}, 2021.

\bibitem[Silver \& Sutton(2025)Silver and Sutton]{silver2025era}
Silver, D. and Sutton, R.~S.
\newblock Welcome to the era of experience, 2025.
\newblock Preprint of a chapter in \emph{Designing an Intelligence}, MIT Press.

\bibitem[Sun et~al.(2025)Sun, Liu, Zang, Cao, Dong, Wu, Lin, and
  Wang]{sun2025seagent}
Sun, Z., Liu, Z., Zang, Y., Cao, Y., Dong, X., Wu, T., Lin, D., and Wang, J.
\newblock {SEAgent: Self-Evolving Computer Use Agent with Autonomous Learning
  from Experience}.
\newblock \emph{arXiv preprint arXiv:2508.04700}, 2025.

\bibitem[Tan et~al.(2026)Tan, Cao, Wang, and Duan]{tan2026searchmaster}
Tan, W., Cao, Q., Wang, J., and Duan, N.
\newblock {SearchMaster: Grounded and Regulated Self-Play for Search Agents}.
\newblock \emph{arXiv preprint arXiv:2608.01822}, 2026.

\bibitem[Trivedi et~al.(2022)Trivedi, Balasubramanian, Khot, and
  Sabharwal]{trivedi2022musique}
Trivedi, H., Balasubramanian, N., Khot, T., and Sabharwal, A.
\newblock {MuSiQue: Multihop Questions via Single-hop Question Composition}.
\newblock \emph{Transactions of the Association for Computational Linguistics},
  2022.

\bibitem[Vygotsky(1978)]{vygotsky1978mind}
Vygotsky, L.~S.
\newblock \emph{Mind in Society: The Development of Higher Psychological
  Processes}.
\newblock Harvard University Press, 1978.

\bibitem[Wang et~al.(2023)Wang, Xie, Jiang, Mandlekar, Xiao, Zhu, Fan, and
  Anandkumar]{wang2023voyager}
Wang, G., Xie, Y., Jiang, Y., Mandlekar, A., Xiao, C., Zhu, Y., Fan, L., and
  Anandkumar, A.
\newblock Voyager: An open-ended embodied agent with large language models.
\newblock \emph{arXiv preprint arXiv:2305.16291}, 2023.

\bibitem[Wang et~al.(2022{\natexlab{a}})Wang, Yang, Huang, Jiao, Yang, Jiang,
  Majumder, and Wei]{wang2022e5}
Wang, L., Yang, N., Huang, X., Jiao, B., Yang, L., Jiang, D., Majumder, R., and
  Wei, F.
\newblock {Text Embeddings by Weakly-Supervised Contrastive Pre-training}.
\newblock \emph{arXiv preprint arXiv:2212.03533}, 2022{\natexlab{a}}.

\bibitem[Wang et~al.(2022{\natexlab{b}})Wang, Jansen, C{\^o}t{\'e}, and
  Ammanabrolu]{wang2022scienceworld}
Wang, R., Jansen, P., C{\^o}t{\'e}, M.-A., and Ammanabrolu, P.
\newblock Scienceworld: Is your agent smarter than a 5th grader?
\newblock \emph{arXiv preprint arXiv:2203.07540}, 2022{\natexlab{b}}.

\bibitem[Wang et~al.(2026)Wang, Xu, Liu, Wang, Han, Yao, Yao, and
  He]{wang2026agentworld}
Wang, Z., Xu, C., Liu, B., Wang, Y., Han, S., Yao, Z., Yao, H., and He, Y.
\newblock {Agent World Model: Infinity Synthetic Environments for Agentic
  Reinforcement Learning}.
\newblock \emph{arXiv preprint arXiv:2602.10090}, 2026.

\bibitem[Wang et~al.(2024)Wang, Mao, Fried, and Neubig]{wang2024awm}
Wang, Z.~Z., Mao, J., Fried, D., and Neubig, G.
\newblock Agent workflow memory.
\newblock \emph{arXiv preprint arXiv:2409.07429}, 2024.

\bibitem[Wei et~al.(2025)Wei, Sun, McMilin, Gehring, Zhang, Synnaeve, Fried,
  Zhang, and Wang]{wei2025selfplay}
Wei, Y., Sun, Z., McMilin, E., Gehring, J., Zhang, D., Synnaeve, G., Fried, D.,
  Zhang, L., and Wang, S.
\newblock {Toward Training Superintelligent Software Agents through Self-Play
  SWE-RL}.
\newblock \emph{arXiv preprint arXiv:2512.18552}, 2025.

\bibitem[Xia et~al.(2025)Xia, Zeng, Liu, Qin, Wu, Zhou, Xiong, and
  Yao]{xia2025agent0}
Xia, P., Zeng, K., Liu, J., Qin, C., Wu, F., Zhou, Y., Xiong, C., and Yao, H.
\newblock {Agent0: Unleashing Self-Evolving Agents from Zero Data via
  Tool-Integrated Reasoning}.
\newblock \emph{arXiv preprint arXiv:2511.16043}, 2025.

\bibitem[Xia et~al.(2026)Xia, Han, Wang, Chen, Zhuang, Lee, Huang, Yu, CuiZhu,
  Ming, et~al.]{xia2026rrsi}
Xia, P., Han, R., Wang, Z., Chen, Y., Zhuang, Y., Lee, Y., Huang, C., Yu, H.,
  CuiZhu, Z., Ming, Y., et~al.
\newblock {RRSI: Regularized Recursive Self-Improvement of Agent Harnesses}.
\newblock \emph{arXiv preprint arXiv:2609.24972}, 2026.

\bibitem[Yang et~al.(2025)Yang, Li, Yang, Zhang, Hui, Zheng, Yu, Gao, Huang,
  Lv, et~al.]{yang2025qwen3}
Yang, A., Li, A., Yang, B., Zhang, B., Hui, B., Zheng, B., Yu, B., Gao, C.,
  Huang, C., Lv, C., et~al.
\newblock {Qwen3 Technical Report}.
\newblock \emph{arXiv preprint arXiv:2505.09388}, 2025.

\bibitem[Yang et~al.(2018)Yang, Qi, Zhang, Bengio, Cohen, Salakhutdinov, and
  Manning]{yang2018hotpotqa}
Yang, Z., Qi, P., Zhang, S., Bengio, Y., Cohen, W.~W., Salakhutdinov, R., and
  Manning, C.~D.
\newblock {HotpotQA: A Dataset for Diverse, Explainable Multi-hop Question
  Answering}.
\newblock In \emph{Proceedings of the 2018 Conference on Empirical Methods in
  Natural Language Processing}, 2018.

\bibitem[Yao et~al.(2022)Yao, Chen, Yang, and Narasimhan]{yao2022webshop}
Yao, S., Chen, H., Yang, J., and Narasimhan, K.
\newblock Webshop: Towards scalable real-world web interaction with grounded
  language agents.
\newblock \emph{arXiv preprint arXiv:2207.01206}, 2022.

\bibitem[Yu et~al.(2025)Yu, Liang, Huang, Panaganti, Fang, Mi, and
  Yu]{yu2025rfew}
Yu, W., Liang, Z., Huang, C., Panaganti, K., Fang, T., Mi, H., and Yu, D.
\newblock {Guided Self-Evolving LLMs with Minimal Human Supervision}.
\newblock \emph{arXiv preprint arXiv:2512.02472}, 2025.

\bibitem[Yue et~al.(2025)Yue, Chen, Lu, Zhao, Wang, Yue, Song, and
  Huang]{yue2025does}
Yue, Y., Chen, Z., Lu, R., Zhao, A., Wang, Z., Yue, Y., Song, S., and Huang, G.
\newblock {Does Reinforcement Learning Really Incentivize Reasoning Capacity in
  LLMs Beyond the Base Model?}
\newblock \emph{arXiv preprint arXiv:2504.13837}, 2025.

\bibitem[Yue et~al.(2026)Yue, Upasani, Yang, Ge, Nie, Mao, Liu, and
  Wang]{yue2026drzero}
Yue, Z., Upasani, K., Yang, X., Ge, S., Nie, S., Mao, Y., Liu, Z., and Wang, D.
\newblock {Dr. Zero: Self-Evolving Search Agents without Training Data}.
\newblock \emph{arXiv preprint arXiv:2601.07055}, 2026.

\bibitem[Zhai et~al.(2025)Zhai, Tao, Chen, Zou, Chen, Fu, Mai, Yu, Deng, Cao,
  et~al.]{zhai2025agentevolver}
Zhai, Y., Tao, S., Chen, C., Zou, A., Chen, Z., Fu, Q., Mai, S., Yu, L., Deng,
  J., Cao, Z., et~al.
\newblock {AgentEvolver: Towards Efficient Self-Evolving Agent System}.
\newblock \emph{arXiv preprint arXiv:2511.10395}, 2025.

\bibitem[Zhang et~al.(2026{\natexlab{a}})Zhang, Zhang, Li, Zhang, Chen, Zhang,
  Bai, and Hu]{zhang2026selfharness}
Zhang, H., Zhang, S., Li, K., Zhang, C., Chen, Y., Zhang, Y., Bai, L., and Hu,
  S.
\newblock {Self-Harness: Harnesses That Improve Themselves}.
\newblock \emph{arXiv preprint arXiv:2606.09498}, 2026{\natexlab{a}}.

\bibitem[Zhang et~al.(2025{\natexlab{a}})Zhang, Hu, Lu, Lange, and
  Clune]{zhang2025darwin}
Zhang, J., Hu, S., Lu, C., Lange, R., and Clune, J.
\newblock {Darwin G{\"o}del Machine}: Open-ended evolution of self-improving
  agents.
\newblock \emph{arXiv preprint arXiv:2505.22954}, 2025{\natexlab{a}}.

\bibitem[Zhang et~al.(2025{\natexlab{b}})Zhang, Chen, Liu, Xue, Liao, Liu,
  Wang, Ning, Chen, Fu, et~al.]{zhang2025earlyexperience}
Zhang, K., Chen, X., Liu, B., Xue, T., Liao, Z., Liu, Z., Wang, X., Ning, Y.,
  Chen, Z., Fu, X., et~al.
\newblock {Agent Learning via Early Experience}.
\newblock \emph{arXiv preprint arXiv:2510.08558}, 2025{\natexlab{b}}.

\bibitem[Zhang et~al.(2025{\natexlab{c}})Zhang, Hu, Upasani, Ma, Hong,
  Kamanuru, Rainton, Wu, Ji, Li, et~al.]{zhang2025ace}
Zhang, Q., Hu, C., Upasani, S., Ma, B., Hong, F., Kamanuru, V., Rainton, J.,
  Wu, C., Ji, M., Li, H., et~al.
\newblock {Agentic Context Engineering: Evolving Contexts for Self-Improving
  Language Models}.
\newblock \emph{arXiv preprint arXiv:2510.04618}, 2025{\natexlab{c}}.

\bibitem[Zhang et~al.(2026{\natexlab{b}})Zhang, Chen, Zhang, Ding, Wang, Wang,
  Huang, Zhang, Zhu, Wang, et~al.]{zhang2026arenarl}
Zhang, Q., Chen, B., Zhang, F., Ding, R., Wang, S., Wang, Q., Huang, Y., Zhang,
  H., Zhu, R., Wang, P., et~al.
\newblock {ArenaRL: Scaling RL for Open-Ended Agents via Tournament-based
  Relative Ranking}.
\newblock \emph{arXiv preprint arXiv:2601.06487}, 2026{\natexlab{b}}.

\bibitem[Zhang et~al.(2025{\natexlab{d}})Zhang, Li, Long, Zhang, Lin, Yang,
  Xie, Yang, Liu, Lin, et~al.]{zhang2025qwen3emb}
Zhang, Y., Li, M., Long, D., Zhang, X., Lin, H., Yang, B., Xie, P., Yang, A.,
  Liu, D., Lin, J., et~al.
\newblock {Qwen3 Embedding: Advancing Text Embedding and Reranking Through
  Foundation Models}.
\newblock \emph{arXiv preprint arXiv:2506.05176}, 2025{\natexlab{d}}.

\bibitem[Zhang et~al.(2026{\natexlab{c}})Zhang, Fang, Chen, and
  Pechenizkiy]{zhang2026qevolve}
Zhang, Y., Fang, M., Chen, Z., and Pechenizkiy, M.
\newblock {Self-evolving LLM agents with in-distribution Optimization}.
\newblock \emph{arXiv preprint arXiv:2606.07367}, 2026{\natexlab{c}}.

\bibitem[Zhang et~al.(2026{\natexlab{d}})Zhang, Zhu, Chong, Tu, Zhang, Chai,
  Wang, Lin, Yin, and Zhao]{zhang2026piplay}
Zhang, Y., Zhu, Y., Chong, W., Tu, S., Zhang, Q., Chai, J., Wang, X., Lin, W.,
  Yin, G., and Zhao, D.
\newblock {$\pi$-Play: Multi-Agent Self-Play via Privileged Self-Distillation
  without External Data}.
\newblock \emph{arXiv preprint arXiv:2604.14054}, 2026{\natexlab{d}}.

\bibitem[Zhao et~al.(2025)Zhao, Wu, Yue, Wu, Xu, Yue, Lin, Wang, Wu, Zheng,
  et~al.]{zhao2025absolute}
Zhao, A., Wu, Y., Yue, Y., Wu, T., Xu, Q., Yue, Y., Lin, M., Wang, S., Wu, Q.,
  Zheng, Z., et~al.
\newblock {Absolute Zero: Reinforced Self-play Reasoning with Zero Data}.
\newblock \emph{arXiv preprint arXiv:2505.03335}, 2025.

\bibitem[Zhao et~al.(2026)Zhao, Xie, Liu, Huang, Pang, Chen, and
  Grover]{zhao2026opsd}
Zhao, S., Xie, Z., Liu, M., Huang, J., Pang, G., Chen, F., and Grover, A.
\newblock {Self-Distilled Reasoner: On-Policy Self-Distillation for Large
  Language Models}.
\newblock \emph{arXiv preprint arXiv:2601.18734}, 2026.

\bibitem[Zhong et~al.(2020)Zhong, Lewis, Wang, and
  Zettlemoyer]{zhong2020grounded}
Zhong, V., Lewis, M., Wang, S.~I., and Zettlemoyer, L.
\newblock {Grounded Adaptation for Zero-shot Executable Semantic Parsing}.
\newblock In \emph{Proceedings of the 2020 Conference on Empirical Methods in
  Natural Language Processing (EMNLP)}, 2020.

\bibitem[Zhou et~al.(2024)Zhou, Yang, Lin, Bai, Zhou, Wang, Levine, and
  Li]{zhou2024pae}
Zhou, Y., Yang, Q., Lin, K., Bai, M., Zhou, X., Wang, Y.-X., Levine, S., and
  Li, E.
\newblock {Proposer-Agent-Evaluator(PAE): Autonomous Skill Discovery For
  Foundation Model Internet Agents}.
\newblock \emph{arXiv preprint arXiv:2412.13194}, 2024.

\bibitem[Zhou et~al.(2025)Zhou, Levine, Weston, Li, and
  Sukhbaatar]{zhou2025selfchallenging}
Zhou, Y., Levine, S., Weston, J., Li, X., and Sukhbaatar, S.
\newblock {Self-Challenging Language Model Agents}.
\newblock \emph{arXiv preprint arXiv:2506.01716}, 2025.

\bibitem[Zhuang et~al.(2024)Zhuang, Zhang, Cheng, Yang, Liu, Huang, Lin,
  Rajmohan, Zhang, and Zhang]{zhuang2024efficientrag}
Zhuang, Z., Zhang, Z., Cheng, S., Yang, F., Liu, J., Huang, S., Lin, Q.,
  Rajmohan, S., Zhang, D., and Zhang, Q.
\newblock {EfficientRAG: Efficient Retriever for Multi-Hop Question Answering}.
\newblock In \emph{Proceedings of the 2024 Conference on Empirical Methods in
  Natural Language Processing (EMNLP)}, 2024.

\end{thebibliography}
\bibliographystyle{icml2027}

\newpage
\appendix
\onecolumn

\section{Implementation details}
\label{app:domains}

\begin{table*}[t]
\centering
\caption{Instantiation of \method{} in each domain. Only the supervised baselines use the labelled training set $\dtrain$. In the simulated environments, \method{} uses only the environments of the training split, with no information from their tasks.}
\label{tab:domains}
\small
\setlength{\tabcolsep}{3pt}
\renewcommand{\arraystretch}{1.2}
\newcolumntype{Y}[1]{>{\raggedright\arraybackslash}p{#1}}
\begin{adjustbox}{max width=\linewidth}
\begin{tabular}{@{}>{\raggedright\arraybackslash}p{3.1cm}Y{3.1cm}Y{3.2cm}Y{2.4cm}Y{4.8cm}@{}}
\toprule
 & \textbf{ALFWorld} & \textbf{ScienceWorld} & \textbf{WebShop} & \textbf{SearchQA} \\
\midrule
\multicolumn{5}{@{}l}{\textit{Data}} \\
Training set $\dtrain$ & 3,553 games & 3,592 variations & 6,410 goals & 169,615 questions \\
Test set (seen/unseen) & 140 / 134 games & 1,796 / 1,819 variations & 512 goals & 22,523 questions in 4 benchmarks \\
\midrule
\addlinespace[1pt]\multicolumn{5}{@{}l}{\textit{Roles}} \\
Proposer reads & objects and receptacles of a training household & rooms and objects of a training lab scene & one catalog product page & a seed entity and a path of documents \\
Judge reads & \multicolumn{3}{l}{task and the full episode: every action and the reply of the environment} & the task, the solver's episode
\\
\midrule
\addlinespace[1pt]\multicolumn{5}{@{}l}{\textit{Training and evaluation}} \\
Rounds $\times$ steps & $5 \times 50$ & $5 \times 50$ & $4 \times 50$ & $3 \times 50$ \\
Episodes $G$ per task & 8 & 8 & 8 & 5 \\
Steps per episode & 30 actions (50 at test) & 30 actions & 15 actions & 5 searches \\
Test episodes per task & 3 & 3 & 1 & 1 (greedy) \\
\bottomrule
\end{tabular}
\end{adjustbox}
\vspace{-15pt}
\end{table*}

All three roles start from $\theta_0$ and train with full parameters in verl \citep{sheng2024hybridflow}, with AdamW and the default hyperparameters of verl.
GRPO on the full labelled training set uses the same solver prompt, harness and hyperparameters as the solver of \method{}. ICL puts labelled examples of the training set in the solver prompt, with three sets of examples. Search-R1 is as reported by \citet{zhang2026piplay}.
The solver trains by GRPO for 50 steps per round.
For a fair comparison, we fix the number of rounds $K$ (Table~\ref{tab:domains}) before training, from the GRPO baseline.
GRPO on the full labelled training set converges after a set number of solver steps, and $K$ rounds of \method{} give the solver the same number of steps.
We do not choose $K$ by the convergence of \method{} itself, such as the drop in the learnable share (\S\ref{sec:conditions}).
The parametric self-improvement baselines run the same rounds, and every trained baseline the same number of solver steps (Appendix~\ref{app:baselines}).
The judge also trains by GRPO.
The proposer trains by policy gradient on the reward of Eq.~\ref{eq:proposer}, since its rollouts are slower than the solver's. Its novelty term uses the embeddings of Qwen3-Embedding-0.6B \citep{zhang2025qwen3emb}.

Table~\ref{tab:domains} gives how each domain instantiates the three roles.
In SearchQA, inspired by \citep{huang2024targa,an2025thread,qian2026drfree}, the proposer starts from a seed entity and builds a question from a path of the Wikidata5M documents, \textit{i.e.,} documents with connecting entities. The entity at the end of the path is the reference answer, which comes with the proposed question, not from the environment: as in the other domains, the training uses no given verifier and no labelled question. The prompts of each role are in Appendix~\ref{app:prompts}.

\section{Baselines}
\label{app:baselines}
\textbf{Parametric self-improvement without a judge.} R-Zero \citep{huang2025rzero} and Self-Challenging \citep{zhou2025selfchallenging} were not evaluated in the multi-step environments that we test, so we implement them there with the base model, solver training (GRPO for the same rounds and steps) and test protocol of \method{}.
R-Zero rewards the solver with the majority outcome of its episodes. Self-Challenging rewards the solver with a check the proposer writes with each task. 

\textbf{Ablations with a judge.} These runs (Figure~\ref{fig:abl_rounds}, Table~\ref{tab:ablation_qa}) are \method{} with the proposer, the judge or both fixed. A fixed role is $\theta_0$ itself. Its inputs change with the solver: the tasks of a fixed proposer are still selected by the success of the current solver, and a fixed judge grades the episodes of the current solver. Everything else is as in \method{}.

\textbf{Other data-free methods.} In SearchQA, we take the results of four data-free methods as reported (Table~\ref{tab:qa}). SQLM \citep{chen2025sqlm} rewards the solver with the majority vote of its own answers. Dr.~Zero \citep{yue2026drzero} trains a proposer rewarded for questions of moderate difficulty for the solver, and rewards the solver with a match with the proposer's answer. Dr.~Free \citep{qian2026drfree} builds questions from paths of documents and rewards the proposer for questions that need the evidence of the path. $\pi$-Play \citep{zhang2026piplay} adds self-distillation from a teacher that sees how each question is built.

\begin{table}[t]
\centering
\caption{The role ablation of Figure~\ref{fig:abl_rounds} on four multi-hop SearchQA benchmarks: exact match (\%) after round 3. Avg.: mean of the four, the SearchQA panel of Figure~\ref{fig:abl_rounds}. Every run trains on as many questions per round as the full loop.}
\label{tab:ablation_qa}
\footnotesize
\setlength{\tabcolsep}{3pt}
\begin{adjustbox}{max width=\linewidth}
\begin{tabular}{@{}llccccc@{}}
\toprule
\textbf{Proposer} & \textbf{Judge} & HotpotQA & 2Wiki & MuSiQue & Bamboogle & \textbf{Avg.} \\
\midrule
\multicolumn{2}{@{}l}{$\theta_0$, before training} & 28.7 & 26.5 & 9.7 & 36.3 & 25.3 \\
\midrule
\multicolumn{7}{@{}l}{\textit{Without a judge}} \\
Trained & Majority vote       & 39.4 & 43.3 & 17.6 & 40.0 & 35.1 \\
Fixed   & Proposer's verifier & 40.3 & 41.5 & 19.8 & 44.0 & 36.4 \\
Trained & Proposer's verifier & 41.0 & 41.1 & 18.6 & 47.2 & 37.0 \\
\midrule
\multicolumn{7}{@{}l}{\textit{With a judge}} \\
Fixed   & Fixed               & 40.5 & 41.3 & 20.9 & 40.0 & 35.7 \\
Trained & Fixed               & 41.0 & 40.8 & 21.1 & 44.0 & 36.7 \\
Fixed   & Trained             & 39.8 & 42.6 & 18.9 & 44.0 & 36.3 \\
Trained & Trained             & 41.0 & 44.4 & 20.4 & 45.6 & 37.9 \\
\bottomrule
\end{tabular}
\end{adjustbox}
\end{table}

\section{Variation over seeds}
\label{app:paired}
\label{app:multiseed}

Each seed reruns the whole loop from $\theta_0$ (Tables~\ref{tab:multiseed} and~\ref{tab:multiseed_qa}).
\providecommand{\tbdm}[1]{\tbd\textsuperscript{\note{#1}}}
\begin{table*}[t]
\centering
\caption{Success rate (\%) of the 4B model, mean $\pm$ standard deviation over three seeds.}
\label{tab:multiseed}
\small
\setlength{\tabcolsep}{5pt}
\begin{adjustbox}{max width=\linewidth}
\begin{tabular}{@{}lccccc@{}}
\toprule
 & \multicolumn{2}{c}{\textbf{ALFWorld}} & \multicolumn{2}{c}{\textbf{ScienceWorld}} & \textbf{WebShop} \\
\cmidrule(lr){2-3} \cmidrule(lr){4-5}
\textbf{Method} & seen & unseen & seen & unseen & \\
\midrule
Base model                 & 30.9 $\pm$ 0.9 & 26.9 $\pm$ 1.9 & 18.7 $\pm$ 0.5 & 17.0 $\pm$ 0.4 & \phantom{0}2.2 $\pm$ 0.9 \\
\quad w/ 2-shot ICL        & 37.2 $\pm$ 4.8 & 40.1 $\pm$ 5.5 & 18.4 $\pm$ 1.0 & 16.9 $\pm$ 1.2 & 10.5 $\pm$ 2.7 \\
\quad w/ 4-shot ICL        & 40.1 $\pm$ 3.1 & 44.9 $\pm$ 1.9 & 19.8 $\pm$ 0.6 & 18.0 $\pm$ 0.6 & 12.0 $\pm$ 1.6 \\
\quad w/ 8-shot ICL        & 44.3 $\pm$ 2.7 & 51.4 $\pm$ 2.0 & 19.5 $\pm$ 1.9 & 18.6 $\pm$ 1.0 & 14.4 $\pm$ 1.3 \\
GRPO w/ full training set  & 93.2 $\pm$ 2.2 & 90.5 $\pm$ 1.3 & 35.1 $\pm$ 1.4 & 33.3 $\pm$ 1.3 & 72.3 $\pm$ 2.5 \\
\midrule
\method{}                  & 90.0 $\pm$ 2.1 & 92.5 $\pm$ 2.4 & 37.0 $\pm$ 1.4 & 32.4 $\pm$ 2.0 & 69.5 $\pm$ 2.6 \\
\bottomrule
\end{tabular}
\end{adjustbox}
\end{table*}

\providecommand{\tbdm}[1]{\tbd\textsuperscript{\note{#1}}}
\begin{table*}[t]
\centering
\caption{Exact match (\%) on multi-hop SearchQA benchmarks (4B), mean $\pm$ standard deviation over three seeds. Base model: three greedy runs, which differ only by GPU nondeterminism. ICL: three sets of in-context examples.}
\label{tab:multiseed_qa}
\small
\setlength{\tabcolsep}{5pt}
\begin{adjustbox}{max width=\linewidth}
\begin{tabular}{@{}lccccc@{}}
\toprule
\textbf{Method} & HotpotQA & 2Wiki & MuSiQue & Bamboogle & \textbf{Avg.} \\
\midrule
Base model & 28.7 $\pm$ 0.2 & 26.5 $\pm$ 0.0 & \phantom{0}9.7 $\pm$ 0.2 & 36.3 $\pm$ 0.5 & 25.3 $\pm$ 0.1 \\
\quad w/ 2-shot ICL & 32.0 $\pm$ 1.1 & 28.9 $\pm$ 0.9 & 10.1 $\pm$ 0.1 & 43.2 $\pm$ 0.0 & 28.5 $\pm$ 0.5 \\
\quad w/ 4-shot ICL & 32.3 $\pm$ 1.2 & 29.1 $\pm$ 1.0 & 10.1 $\pm$ 0.6 & 40.8 $\pm$ 0.8 & 28.1 $\pm$ 0.3 \\
\quad w/ 8-shot ICL & 32.0 $\pm$ 0.7 & 29.1 $\pm$ 0.6 & \phantom{0}9.4 $\pm$ 0.3 & 40.8 $\pm$ 2.1 & 27.8 $\pm$ 0.5 \\
\method{} & 41.0 $\pm$ 0.2 & 44.4 $\pm$ 0.6 & 20.4 $\pm$ 0.1 & 45.6 $\pm$ 2.1 & 37.9 $\pm$ 0.6 \\
\bottomrule
\end{tabular}
\end{adjustbox}
\end{table*}

\section{Progress across rounds}
\label{app:rounds}
This section shows the analysis of the capability boundary (\S\ref{sec:boundary}) for the other benchmarks and splits: success on each round's tasks (Appendix~\ref{app:rounds_alfw}), pass@$k$ (Appendix~\ref{app:passk}) and the capability map (Appendix~\ref{app:boundary}).

\subsection{Success on each round's tasks}
\label{app:rounds_alfw}
\label{app:qa_iters}
Table~\ref{tab:rounds_all} gives the success of each solver on the tasks $D_k$ of each round $k$ and on the test set. $\theta_0$ runs on all tasks of each $D_k$, and later solvers on a fixed sample of them.
Success on $D_k$ is checked by the environment's official engine, and in SearchQA by exact match with the answer that comes with the proposed question. Our training does not use this outcome signal, since it does not cover every task a proposer writes. The test rows follow the official protocol of each benchmark (Table~\ref{tab:agents}).
As in \S\ref{sec:boundary}, in most benchmarks each solver gains most on the tasks of its own round, and later solvers keep the bulk of these gains. Test success rises across rounds, with smaller gains in later rounds.
\begin{table*}[t]
\centering
\caption{Success (\%) of each solver on the training tasks $D_k$ of each round and on the test set, as in Figure~\ref{fig:boundary}a, for the remaining benchmarks and splits (4B). ALFWorld: seen split ($D_k$ rows as in Figure~\ref{fig:boundary}a). ScienceWorld: seen and unseen splits, same $D_k$ rows. SearchQA: exact match, $D_k$ against the proposed answer (one run, so the same $D_k$ rows in each block). Darker green: higher, scaled per block.}
\label{tab:rounds_all}
\label{tab:qa_iters}
\includegraphics{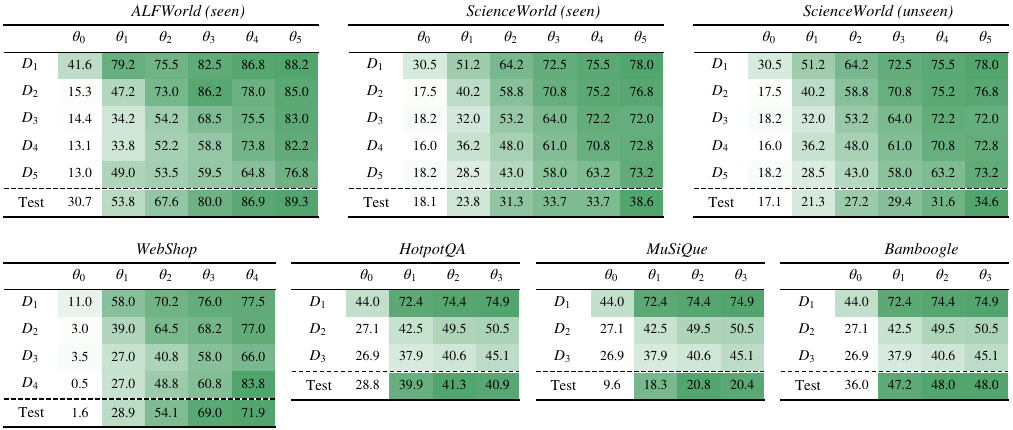}
\end{table*}

\subsection{Pass@$k$}
\label{app:passk}
For each solver and test task, we sample episodes with the official decoding of ALFWorld, ScienceWorld and WebShop. 2Wiki has no official sampling setting since it is evaluated greedily, so we sample at temperature 1.0, as in training \cite{zhuang2024efficientrag,cheng2024interplay}.
With $c$ successes in $n$ episodes, pass@$k$ is estimated as $1 - \binom{n-c}{k} / \binom{n}{k}$ \citep{chen2021codex,cheng2025atomic,yue2025does} and averaged over tasks.
ALFWorld uses every test game (134 unseen, 140 seen). As this many episodes are costly, WebShop uses 250 of its 512 test goals, ScienceWorld 267 unseen and 255 seen variations (up to 12 per task type, each type weighted equally) and 2Wiki 500 random test questions.

\begin{figure*}[t]
  \centering
  \includegraphics{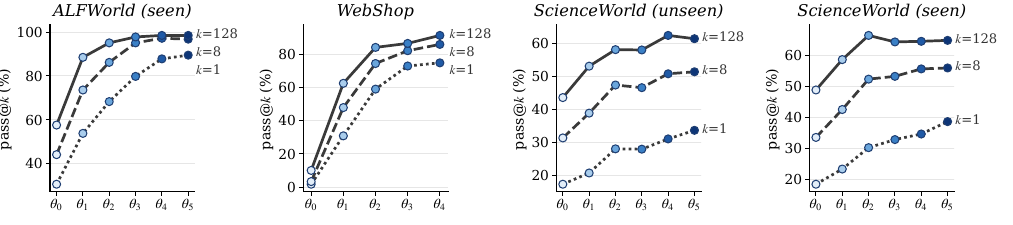}
  \vspace{-15pt}
  \caption{Test pass@$k$ (\%) of each solver as in Figure~\ref{fig:boundary}b, for the remaining benchmarks and splits. Line style: $k$ (dotted 1, dashed 8, solid 128). Point colour: round. Each benchmark has its own scale.}
  \vspace{-10pt}
  \label{fig:passk}
\end{figure*}

Figure~\ref{fig:passk} shows more pass@$k$ results on the test set. The gains are not only a sharpening of $\theta_0$ toward tasks that it already completes: the final solver also completes tasks that $\theta_0$ never completes in any sampled episode, 49/49 in ALFWorld (unseen), 56/58 (seen), 204/225 in WebShop and 46/150 in 2Wiki. This is consistent with the solver learning from its own proposed tasks at its capability boundary (\S\ref{sec:method}), which moves outward across rounds (\S\ref{sec:boundary}).

\subsection{Capability boundary}
\label{app:boundary}

\begin{figure*}[t]
  \centering
  \includegraphics[width=\textwidth]{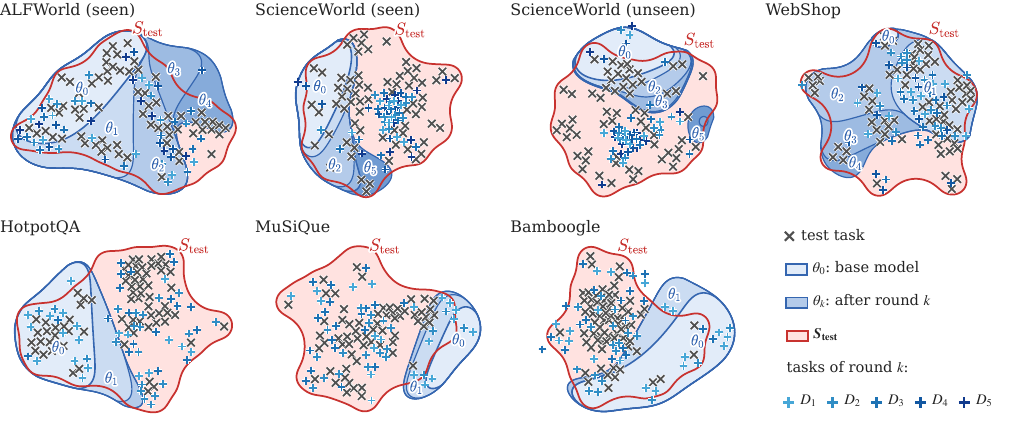}
\vspace{-15pt}
  \caption{The map of Figure~\ref{fig:boundary}c for other benchmarks and splits, with the same symbols and colours.}
  \vspace{-15pt}
  \label{fig:boundary_all}
\end{figure*}

Figure~\ref{fig:boundary_all} draws the map of Figure~\ref{fig:boundary}c for the other benchmarks.
As in the problem definition (\S\ref{sec:problem}, Figure~\ref{fig:overview}a), the map shows the test tasks ($\times$) and the proposed tasks $D_k$ of each round ($+$) in one space. Each task is embedded from its description with Qwen3-Embedding-0.6B and projected to two dimensions with t-SNE. t-SNE preserves local neighbourhoods well (trustworthiness 0.98), so similar tasks lie next to each other.
For readability, we draw 50 to 100 test tasks and 50 to 100 proposed tasks per benchmark.
Every solver attempts all mapped tasks, and its \textit{region} is computed from these outcomes. 
The red line encloses the mapped test tasks and outlines the testing problem space $\stest$. 
Each task carries a 1 if $\theta_k$ completes it and a 0 otherwise.
We place a Gaussian kernel on each task, so every point of the map receives the kernel-weighted share of nearby tasks that $\theta_k$ completes.
We colour the points with the largest share, as many as cover the same fraction of the map as the fraction of the mapped tasks that $\theta_k$ completes.
The region of $\theta_k$ thus lies where its nearby tasks are most often completed, and its size reflects its success on the mapped tasks.
A darker blue marks what each round adds.

As in Figure~\ref{fig:boundary}c, the region of the solver grows across rounds, expanding the capability boundary, with smaller gains in later rounds. It also covers regions outside the testing problem space (\textit{e.g.,} ALFWorld and Bamboogle).

\section{Case studies of proposed and test tasks}
\label{app:cases}
\begin{table*}[t]
\centering
\caption{Tasks inside and outside the testing problem space $\stest$ (4B). Inside $\stest$: the task is of the same kind as a test task (the same task type, object and receptacle in ALFWorld, and the same chain of relations in 2Wiki). Learned: the final solver completes the test task, or reaches a much higher success on the tasks of this kind. Success goes from $\theta_0$ to the final solver.}
\label{tab:cases}
\footnotesize
\setlength{\tabcolsep}{4pt}
\renewcommand{\arraystretch}{1.1}
\begin{adjustbox}{max width=\linewidth}  %
\begin{tabular}{@{}>{\raggedright\arraybackslash}p{2.8cm}>{\raggedright\arraybackslash}p{3.6cm}>{\raggedright\arraybackslash}p{3.4cm}>{\raggedright\arraybackslash}p{7.4cm}@{}}
\toprule
\textbf{Case} & \textbf{Proposed task} & \textbf{Test task} & \textbf{Rationale} \\
\midrule
\multicolumn{4}{@{}l}{\textit{ALFWorld}} \\
Test task, learned & -- & ``put a clean mug in coffee machine.'' & No training task puts an object into the coffee machine. The solver still learns this test task: $\theta_0$ fails all episodes, while $\theta_5$ completes all 9. \\
\addlinespace[3pt]
Proposed task outside $\stest$, learned & ``take a mug from cabinet and place it on dining table'' & -- & The task says where the mug is (``from cabinet''), which no test task does. Success on proposed tasks that name the place rises from 80\% ($\theta_0$) to 97\% ($\theta_5$). \\
\addlinespace[3pt]
Test task, not learned & -- & ``put some watch on safe.'' & No training task puts an object on safe. The final solver still fails here: $\theta_5$ barely finds the watch in a closed drawer. \\
\midrule
\multicolumn{4}{@{}l}{\textit{2WikiMultiHopQA}} \\
Proposed task inside $\stest$, learned & ``Who was the grandfather of Gustaf Wathier Hamilton?'' & ``Who is Charles Bretagne Marie De La Trémoille's paternal grandfather?'' & The solver learns from proposed questions of this kind. Success on the test questions of this kind rises from 14\% to 44\%, as much on maternal-grandmother questions, which no training question asks (12\% to 40\%). \\
\addlinespace[3pt]
Proposed task outside $\stest$, learned & ``In which county is the city where Henry Clay Work was born located?'' & -- & No test question asks a ``located in'' chain, yet such chains are 24\% of the proposed questions. Success on them rises from 28\% to 51\%. \\
\addlinespace[3pt]
Proposed task inside $\stest$, not learned & ``In which city did the director of Ski Party die?'' & ``Where did the director of film Cavalry (1936 American Film) die?'' & The solver trains on questions of this kind, but success on the test questions of this kind stays low (7\% to 13\%). In about two thirds of the failures, $\theta_3$ never finds the director, as many test films are minor. \\
\bottomrule
\end{tabular}
\end{adjustbox}
\end{table*}

Figure~\ref{fig:boundary}c shows the testing problem space $\stest$ (inside the red line), the proposed tasks ($+$), and the region where each solver completes tasks (blue). We study tasks where these sets overlap. Inside $\stest$, we show test tasks and proposed tasks that the final solver learns or does not learn. Outside $\stest$, we show proposed tasks that the solver learns, which mark gains beyond the benchmark. Table~\ref{tab:cases} gives examples in ALFWorld and 2Wiki. The solver learns proposed tasks both inside and outside $\stest$, and also generalizes to parts of $\stest$ that no training task covers, such as putting a clean mug in the coffee machine. Some tasks inside $\stest$ stay unlearned. They need a step that the solver rarely takes, such as finding an object in a closed drawer or finding the director of a minor film.

We also study how the proposed tasks become harder across rounds (\S\ref{sec:boundary} and \S\ref{sec:conditions}).
\begin{table}[t]
\centering
\caption{Proposed tasks in ALFWorld, one example per row. Success (\%) of $\theta_0$ and of the solver before and after round $k$, over all tasks of the same kind in the sample of round $k$ in Figure~\ref{fig:boundary}a (16 to 18 tasks, 4 episodes each).}
\label{tab:round_examples}
\small
\setlength{\tabcolsep}{4pt}
\begin{tabular}{@{}c>{\raggedright\arraybackslash}p{8.9cm}ccc@{}}
\toprule
$k$ & Example task in $D_k$ & $\theta_0$ & $\theta_{k-1}$ & $\theta_k$ \\
\midrule
\multicolumn{5}{@{}l}{\textit{Cleaning tasks}} \\
1 & ``clean a spoon with the sinkbasin and place it in a countertop'' & 38 & 38 & 72 \\
2 & ``clean a soapbar with the sinkbasin and place it in the countertop'' & 12 & 38 & 65 \\
3 & ``a clean potato is placed in a fridge'' & 11 & 61 & 90 \\
4 & ``a clean spoon is placed in a drawer'' & 1 & 56 & 69 \\
5 & ``a clean dishsponge in a shelf'' & 9 & 61 & 94 \\
\bottomrule
\end{tabular}
\end{table}

Table~\ref{tab:round_examples} shows one proposed cleaning task in ALFWorld from each round.
In these examples, early tasks name the tool, while later ones often state only the end state and leave the solver to find the tool.
The success of $\theta_0$ on cleaning tasks falls from over a third in round 1 to about a tenth in later rounds, while the solver of each round still improves on the tasks of its round.

\section{Compute}
\label{app:compute}
A full run of \method{} takes about 120 H100 GPU-hours in ALFWorld, 230 in ScienceWorld, 90 in WebShop and 210 in SearchQA.
In ALFWorld, GRPO on the full training set takes about 60 for the same number of solver steps. \method{} costs about twice as much, since the solver also attempts every proposed task and the proposer and the judge train in every round.

\section{Prompts}
\label{app:prompts}
We show the template of each role for the agentic domains and for SearchQA.
Braces mark the parts that each domain fills in (Table~\ref{tab:prompt_slots}): \texttt{\{x\}} is the task, \texttt{\{n\}} the number of tasks to write, \texttt{\{start\}} and \texttt{\{contents\}} the text description of the environment $e$ (what the agent sees at the start and what $e$ contains), \texttt{\{history\}} the most recent steps, \texttt{\{admissible actions\}} the valid actions, \texttt{\{answer\}} the answer that comes with a proposed question, and \texttt{\{seed\}}, \texttt{\{type\}} and \texttt{\{description\}} a seed entity with its type and description. ``\dots'' marks shortened text.
All judgments end with a verdict token. The probability of a verdict is the judge's probability of that token, and a progress judgment averages both orders of the two episodes (\S\ref{sec:round}).

\begin{table}[t]
\centering
\caption{Domain-specific parts of the prompt templates (agentic domains). Actions and observations follow the official environments.}
\label{tab:prompt_slots}
\footnotesize
\setlength{\tabcolsep}{6pt}
\renewcommand{\arraystretch}{1.15}
\begin{tabular}{@{}>{\raggedright\arraybackslash}p{2.4cm}>{\raggedright\arraybackslash}p{4.3cm}>{\raggedright\arraybackslash}p{4.5cm}>{\raggedright\arraybackslash}p{4.3cm}@{}}
\toprule
\textbf{Slot} & \textbf{ALFWorld} & \textbf{ScienceWorld} & \textbf{WebShop} \\
\midrule
\texttt{\{environment\}} & a text-based household simulator & a text-based simulator of elementary science experiments & a simulated online store \\
\addlinespace[2pt]
\texttt{\{actions\}} & go to, open, take, move, heat, cool, clean, use (a lamp), \dots & look, focus on, move, open, activate, pour, mix, connect, \dots & search, click a product, click an option value, buy \\
\addlinespace[2pt]
\texttt{\{contents\}} & the receptacles and the objects in each & the rooms and the objects in each & one product page: title, price, options, features \\
\addlinespace[2pt]
\texttt{\{episode\}} & \multicolumn{3}{l}{the full episode: every action and the observation of the environment} \\
\bottomrule
\end{tabular}
\end{table}
\FloatBarrier

\paragraph{Proposer, agentic domains.}
\begin{Verbatim}[frame=single,fontsize=\footnotesize,breaklines=true,breakanywhere=true]
[system]
You write tasks for {environment}. A task is an instruction to the agent: what to achieve, never the steps to get there.

[user]
The actions of the environment: {actions}.
An environment. The agent starts here: {start}
What the environment contains at the start: {contents}

Write {n} DIFFERENT tasks for an agent in this environment. Rules:
1. Name only objects of this environment, as the listing names them.
2. The task must not be completed already at the start.
3. The task must be possible with the actions of the environment.
4. State only the goal, in one short sentence.
Think briefly inside <reasoning> </reasoning>, then give each task inside its own <task> </task>.
\end{Verbatim}

\paragraph{Proposer, SearchQA.}
\begin{Verbatim}[frame=single,fontsize=\footnotesize,breaklines=true,breakanywhere=true]
[user]
You write one question for a student model that answers by searching Wikipedia documents.
Tools (one call per turn inside <tool_call> </tool_call>):
- read(entity): the Wikipedia document of an entity and the entities it links to.
- search(query): the student's own search over the documents, to see what it will find.
Rules:
1. Build a chain of 1 to 4 linked documents: the first document is the subject of the question, each next document is an entity linked from the previous one, and the last one gives the answer. The seed entity must be in the chain.
2. The question names the subject only, never the answer or an entity in between, and says what kind of answer it wants, so that exactly one answer fits.
3. ...
Seed entity: {seed} ({type}). {description}
Reason briefly inside <reasoning> </reasoning> before each tool call. When the chain is ready, end with:
<chain> 1. subject | link | entity ... </chain>
<question> ... </question>
<answer> ... </answer>
\end{Verbatim}

\paragraph{Solver, agentic domains.}
\begin{Verbatim}[frame=single,fontsize=\footnotesize,breaklines=true,breakanywhere=true]
[user, step t]
You are an expert agent operating in {environment}. Your task is to: {x}
Prior to this step, you have already taken {t-1} step(s). Below are the most recent observations and the corresponding actions you took: {history}
You are now at step {t} and your current observation is: {o_{t-1}}
Your admissible actions of the current situation are: [{admissible actions}].
Now it's your turn to take an action. You should first reason briefly about the current situation inside <reasoning> </reasoning>. Then choose an admissible action for the current step and present it within <action> </action> tags.
\end{Verbatim}

\paragraph{Solver, SearchQA.}
\begin{Verbatim}[frame=single,fontsize=\footnotesize,breaklines=true,breakanywhere=true]
[user]
Answer the given question. You must conduct reasoning inside <reasoning> and </reasoning> first every time you get new information. After reasoning, if you find you lack some knowledge, you can call a search engine by <tool_call> query </tool_call> and it will return the top searched results between <tool_response> and </tool_response>. You can search up to 5 times. If you find no further external knowledge needed, you can directly provide the answer inside <answer> and </answer>, without detailed illustrations. For example, <answer> Beijing </answer>. Question: {x}
\end{Verbatim}

\paragraph{Judge, success.}
\begin{Verbatim}[frame=single,fontsize=\footnotesize,breaklines=true,breakanywhere=true]
[system]
You are a strict judge of an agent acting in {environment}. You see what the agent did and what the environment replied. Judge only from this evidence.

[user]
One attempt at a task. Judge whether the task was completed at any point; later actions do not undo a completed task. An object, a state or a product counts only if it is exactly the one the task names ...
Task: {x}
Start: {start}
Attempt: {episode}
Did the agent complete the task? Reason briefly inside <reasoning> </reasoning>: name what the task asks for, then look in the attempt for the replies of the environment that show it. Then reply with exactly <verdict>Yes</verdict> or <verdict>No</verdict>.

[SearchQA]
Question: {x}
Answer that comes with the question: {answer}
Attempt: {episode}
Does the final answer of the attempt name the same entity, value or choice as this answer? Spelling and formatting may differ; a different entity or extra alternatives do not count. Reason briefly inside <reasoning> </reasoning>, then reply with exactly <verdict>Yes</verdict> or <verdict>No</verdict>.
\end{Verbatim}

\paragraph{Judge, progress.}
\begin{Verbatim}[frame=single,fontsize=\footnotesize,breaklines=true,breakanywhere=true]
[system]
As for the success judgment.

[user]
Two attempts at the same task from the same start.
Task: {x}
Start: {start}
Attempt A: {episode A}
Attempt B: {episode B}
Which attempt made more progress on the task: which completed more of what the task asks for, as the replies of the environment show? Reason briefly inside <reasoning> </reasoning>: name what the task asks for, then check each attempt on its own. Then reply with exactly <verdict>A</verdict> or <verdict>B</verdict>.

[SearchQA]
Question: {x}
Attempt A: {episode A}
Attempt B: {episode B}
Which attempt is better: the one whose searches found more of the facts that the question needs and whose final answer they support? If both are equally supported, prefer the one with more progress. Reason briefly inside <reasoning> </reasoning>, then reply with exactly <verdict>A</verdict> or <verdict>B</verdict>.
\end{Verbatim}

\end{document}